%% file: arxiv_main.tex
\documentclass[twocolumn]{article}

\NewCommandCopy{\CVPRfootnotesize}{\footnotesize}
\usepackage{PRIMEarxiv}
\RenewCommandCopy{\footnotesize}{\CVPRfootnotesize}

\usepackage[utf8]{inputenc} 
\usepackage[T1]{fontenc}    
\usepackage{hyperref}       
\usepackage{url}            
\usepackage{booktabs}       
\usepackage{amsfonts}       
\usepackage{nicefrac}       
\usepackage{microtype}      
\usepackage{lipsum}
\usepackage{fancyhdr}       
\usepackage{graphicx}       
\graphicspath{{media/}}     
\usepackage{amsmath}
\usepackage{lineno}

\title{Probabilistic Projection for Adaptive Camera Optimization in Gaussian Splatting}

\author{
  Kaimin Liao, Luchao Wang, Jing Feng, Zhe Wang, Wei Lin, Yaohua Tang \\
  Moore Threads AI\\
  \texttt{tangyaohua28@gmail.com} \\
}

\begin{document}
\twocolumn[{
    \maketitle
    \input{probproj_abstract}
    \vspace{20pt}
}]
    
    \input{probproj_introduction}

    \input{probproj_related_work}

    \input{probproj_motivation_method}

\input{probproj_experiments}
    
    \newpage
    \section*{LLM Usage Statement}
    We used OpenAI ChatGPT to assist with manuscript drafting and
    editing, technical discussions, and the preparation of LaTeX
    and visualization code.
    The authors take full responsibility for the scientific claims,
    experimental results, citations, and all other content of
    this submission.
    
    {
        \bibliographystyle{unsrt}  
        \bibliography{probproj_references}
    }
    
    \clearpage
    \appendix
    \input{probproj_appendix}

\end{document}

%% file: probproj_abstract.tex
\begin{abstract}
Camera refinement is essential to Gaussian splatting, but large pose errors can misalign projected splats with image observations and weaken the photometric gradients needed for correction. We introduce ProbProj, a probabilistic projection framework for adaptive camera optimization. ProbProj represents each camera pose with a learnable distribution and propagates its covariance to projected splat centers. Marginalizing their coverage produces spatially varying, anisotropic smoothing with amplitude compensation. Jointly optimizing pose means and covariances allows this smoothing to expand under poor alignment and contract as alignment improves, without a prescribed schedule. The same model supports refinement against a fixed scene and joint camera--scene optimization. Integrations into three pipelines spanning VGGT-initialized refinement and COLMAP-free incremental reconstruction demonstrate improvements in camera accuracy and reconstruction quality. Controlled optimization trajectories illustrate adaptive uncertainty during alignment, while component ablations and camera-perturbation experiments examine its role in tracking and joint reconstruction.
\end{abstract}

%% file: probproj_introduction.tex
\section{Introduction}
\label{sec:introduction}

Accurate camera poses are essential for detailed reconstruction with 3D Gaussian Splatting (3DGS)~\cite{kerbl2023gaussians}. Learned geometric methods such as DUSt3R and VGGT~\cite{wang2024dust3r,wang2025vggt} provide strong initial estimates, but residual misalignment can still limit reconstruction quality. Camera refinement is also integral to incremental pipelines, which register incoming images while constructing a shared scene~\cite{fu2024colmapfree,meuleman2025onthefly}. Across these settings, differentiable rendering provides a common means of refining cameras against image observations.

However, differentiability alone does not ensure effective correction of large pose errors. A Gaussian splat interacts most strongly with a local image region. When displaced far from the structure it should explain, its center can receive little useful alignment signal. During joint optimization, reducing opacity or changing the scene can decrease image error without correcting the camera. Persistently misregistered observations may then distort the shared reconstruction. The challenge is to recover useful alignment signals while retaining the detail needed for accurate refinement.

Smoothing can extend the spatial range over which displaced structures interact, as also motivated by coarse-to-fine registration in neural rendering~\cite{lin2021barf}. Yet its appropriate scale depends on the current alignment: insufficient smoothing leaves useful gradients weak, whereas excessive smoothing obscures fine structure. Camera perturbations also produce structured displacements that vary with scene depth and image position. This motivates learning both the extent and spatial structure of smoothing through the camera projection model.

We introduce \textbf{ProbProj} (Fig.~\ref{fig:motivation_schematic}), which represents each camera pose by an optimizable mean and covariance. A local projection model propagates this covariance to each splat center. Analytically marginalizing the resulting coverage broadens the splat footprint with the corresponding amplitude compensation, producing spatially varying, anisotropic smoothing. The rendering objective jointly updates pose means and covariances, allowing uncertainty to expand under poor alignment and contract as alignment improves, without a prescribed schedule. This supports both camera refinement against a fixed scene and joint camera--scene optimization. When pose errors persist, broader coverage can also moderate their influence on the shared scene.

We evaluate ProbProj in On-the-fly NVS~\cite{meuleman2025onthefly}, CF-3DGS~\cite{fu2024colmapfree}, and VGGT-initialized LiteGS~\cite{wang2025vggt,liao2025litegs} on three datasets, covering both incremental reconstruction and refinement from feed-forward predictions. The results demonstrate improved novel view synthesis quality and camera pose accuracy, while experiments with persistent pose errors show reduced interference with the shared scene.

ProbProj provides a unified mechanism for recovering alignment signals and limiting the impact of persistent pose errors: uncertainty expands to facilitate pose correction, contracts as alignment improves, and can remain broad to reduce interference with shared geometry when errors persist. We demonstrate these benefits across incremental and feed-forward-initialized Gaussian splatting pipelines.

%% file: probproj_related_work.tex

\section{Related Work}
\label{sec:related_work}

\paragraph{Joint camera and scene reconstruction.}
Joint optimization of camera parameters and neural scene representations enables reconstruction from unknown or inaccurate poses~\cite{wang2021nerfmm,lin2021barf,bian2023nopenerf,truong2023sparf}.
NeRF-- jointly estimates camera intrinsics, poses, and a radiance field, while NoPe-NeRF uses corrected monocular depth predictions to constrain relative poses.
SPARF combines multi-view correspondence and depth-consistency constraints to handle sparse observations with noisy poses.
Gaussian splatting~\cite{kerbl2023gaussians} also supports online tracking and mapping, including monocular Gaussian Splatting SLAM and RGB-D SplaTAM~\cite{matsuki2024gaussianslam,keetha2024splatam}.
The former directly optimizes poses against a Gaussian map with geometric regularization; the latter uses rendered silhouettes to guide tracking and map expansion.
For incremental reconstruction, CF-3DGS exploits temporal continuity through pairwise tracking, while On-the-fly NVS combines learned-feature initialization, local bundle adjustment, and incremental Gaussian optimization~\cite{fu2024colmapfree,meuleman2025onthefly}.
PCR-GS further stabilizes pose estimation through feature-reprojection and frequency-domain regularization~\cite{wei2025pcrgs}.

\paragraph{Learned initialization and efficient Gaussian optimization.}
Learned geometry and matching provide camera and scene initializations from uncalibrated images~\cite{wang2024dust3r,leroy2024mast3r,duisterhof2025mast3rsfm}.
DUSt3R predicts pairwise pointmaps, while MASt3R adds dense matching features; MASt3R-SfM integrates these predictions into a structure-from-motion pipeline.
Building on MASt3R-SfM and 3DGS-MCMC~\cite{kheradmand2024mcmc}, 3R-GS~\cite{huang2025threeRGS} refines camera and scene estimates with a shared pose refiner and epipolar constraints.
VGGT~\cite{wang2025vggt} directly predicts cameras, depth, pointmaps, and tracks in a feed-forward pass.
Efficient Gaussian methods such as Taming 3DGS, LiteGS, and FastGS reduce training costs through algorithmic and implementation improvements~\cite{mallick2024taming,liao2025litegs,ren2026fastgs}.

\paragraph{Smoothing and conditioning for camera optimization.}
Representation frequency and activation design affect the convergence of rendering-based camera optimization~\cite{lin2021barf,chng2022garf}.
BARF progressively introduces positional-encoding frequencies for coarse-to-fine alignment, whereas GARF uses Gaussian activations without positional encoding.
For Gaussian scenes, GSLoc performs dense differentiable camera alignment with coarse-to-fine blurring~\cite{botashev2024gsloc}.
CamP derives a whitening transform from a proxy projection problem to account for parameter correlations and differences in their effects on image coordinates~\cite{park2023camp}.
Filtering also supports anti-aliased rendering~\cite{barron2021mipnerf,yu2024mipsplatting}: Mip-NeRF integrates positional encoding over conical frustums, while Mip-Splatting combines 3D smoothing with a 2D Mip filter.
These filters address sampling and scale changes.
ProbProj induces adaptive smoothing from learnable camera uncertainty through projection, without prescribing a coarse-to-fine schedule.

\paragraph{Uncertainty-aware reconstruction and rendering.}
Uncertainty in neural and Gaussian scene representations supports view selection and reconstruction-confidence estimation~\cite{pan2022activenerf,goli2024bayesrays,savantaira2025uncertainty}.
ActiveNeRF selects informative observations using estimated uncertainty, while Bayes' Rays constructs a post-hoc volumetric uncertainty field for a trained radiance field.
The latter applies a Laplace approximation to spatial perturbations, estimating uncertainty without retraining the original scene model.
Stochastic Gaussian Splatting learns distributions over scene parameters through variational inference and estimates rendered uncertainty with Monte Carlo sampling.
For localization, UGS-Loc combines pose-hypothesis sampling and Fisher-information-based geometric uncertainty to guide PnP refinement~\cite{kong2026ugsloc}.
Blur-aware Gaussian methods explicitly model blurred image formation~\cite{lee2024deblurring,zhao2024badgaussians}: Deblurring 3D Gaussian Splatting modifies Gaussian covariances to model blur, while BAD-Gaussians jointly recovers exposure-time camera trajectories and scene parameters.
Our focus is a learnable camera distribution optimized through rendering for camera refinement.

%% file: probproj_motivation_method.tex

\section{Motivation: Effective Alignment Gradients}
\label{sec:motivation}
\label{sec:gradient_motivation}

\begin{figure*}[t]
 \centering
 \includegraphics[width=\textwidth]{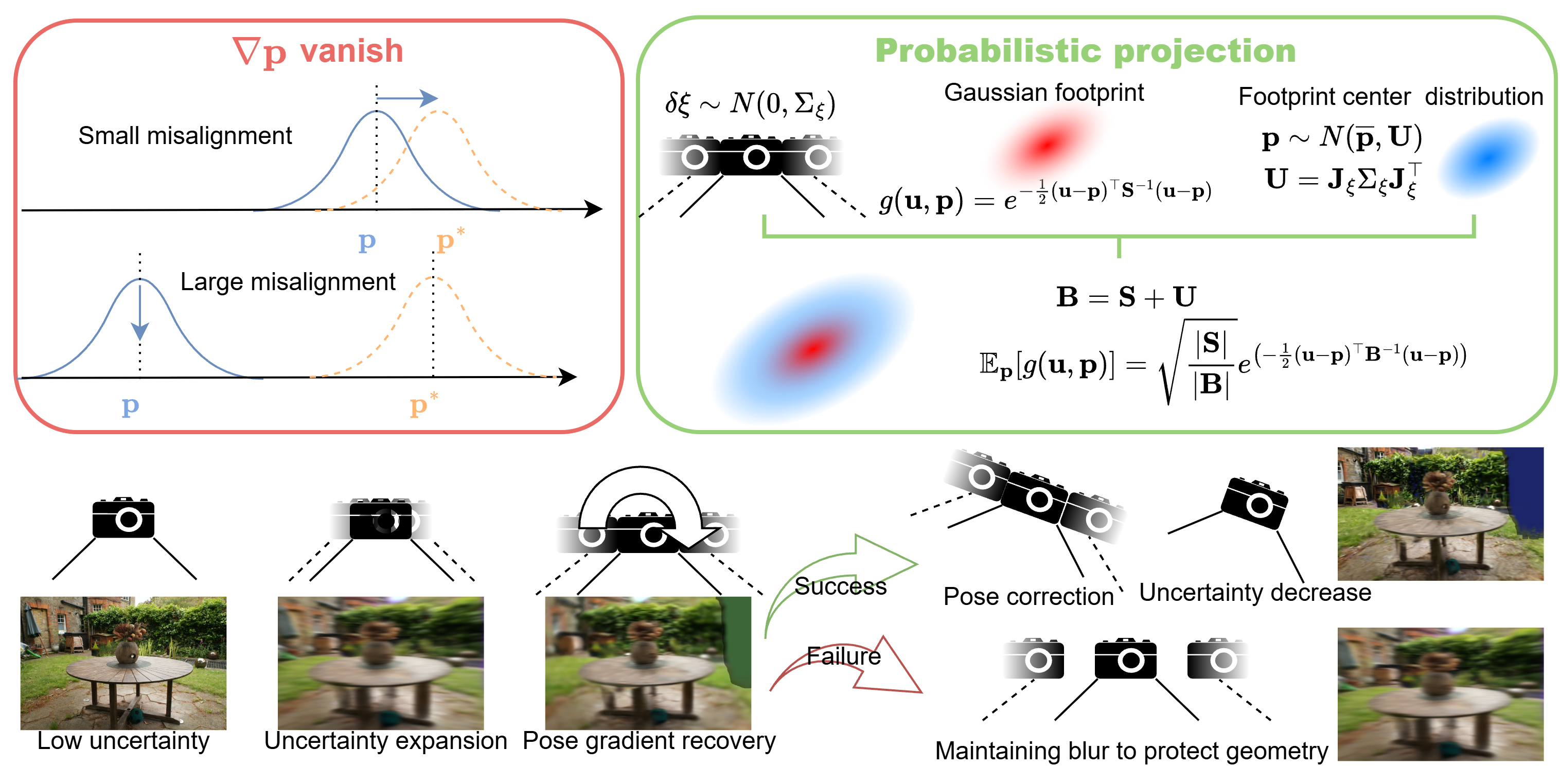}
 \caption{\textbf{Overview of ProbProj.} Top left: large misalignment attenuates projected-center gradients, weakening the signal for pose correction. Top right: learnable pose uncertainty induces a distribution of footprint centers; marginalizing this distribution broadens coverage with a reduced peak. Bottom: uncertainty expands to recover useful pose gradients and contracts after successful alignment. When pose errors persist, sustained uncertainty suppresses image detail, reducing the pressure on shared geometry to fit misaligned observations.}
 \label{fig:motivation_schematic}
\end{figure*}

A splat's local footprint limits the range over which image structure provides an alignment signal (Fig.~\ref{fig:motivation_schematic}, top left). Consider two one-dimensional Gaussians of width $s$, amplitudes $A,A^\star>0$, and center displacement $d=p-p^\star$. Their integrated squared-error loss has derivatives
\begin{equation}
 \begin{aligned}
 \frac{\partial\mathcal L_{\mathrm{1D}}}{\partial p}
 &=\frac{\sqrt\pi AA^\star}{2s}\,d\exp\!\left(-\frac{d^2}{4s^2}\right),\\
 \frac{\partial\mathcal L_{\mathrm{1D}}}{\partial A}
 &=\sqrt\pi s\left[A-A^\star\exp\!\left(-\frac{d^2}{4s^2}\right)\right].
 \end{aligned}
 \label{eq:toy_gradients}
\end{equation}
For large $|d|/s$, the center gradient decays exponentially while the amplitude gradient remains nonzero. Optimization can therefore suppress a misplaced contribution without correcting its location; opacity provides an analogous degree of freedom when color is fixed. The derivation is given in Appendix~\ref{app:alignment}. 

\begin{figure}[t]
 \centering
 \includegraphics[width=0.9\columnwidth]{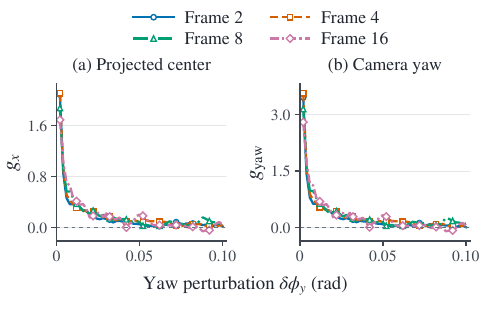}
 \caption{\textbf{Net alignment gradients under yaw perturbations.} (a) $g_x=\sum_i\partial\mathcal L_{\mathrm{rgb}}/\partial p_{i,x}^{\mathrm{ndc}}$; (b) $g_{\mathrm{yaw}}=\partial\mathcal L_{\mathrm{rgb}}/\partial\delta\phi_y$. Colors identify four views of \textit{garden} scene.}
 \label{fig:real_scene_gradients}
\end{figure}

In a fixed \textit{garden} reconstruction, we measure responses to increasing camera-local yaw perturbations using mean squared RGB error $\mathcal L_{\mathrm{rgb}}$. Figure~\ref{fig:real_scene_gradients} reports the signed sum of horizontal projected-center gradients in NDC and the signed yaw derivative. Both become substantially smaller at larger offsets, supporting attenuation of the net directional alignment response. Appendix~\ref{app:gradient_diagnostic} specifies the measurement protocol.

\label{sec:smoothing_motivation}
Broader footprints can expose displaced structure to useful gradients, but excessive smoothing obscures fine alignment. We therefore learn the smoothing through camera uncertainty and projection geometry, allowing its spatial structure and scale to adapt during optimization.

\section{Method}
\label{sec:method}

\subsection{Pose distributions and probabilistic projection}
\label{sec:camera_distribution}
\label{sec:projection}

Given images $\{I_k^\star\}_{k=1}^{K}$ and initial cameras, ProbProj refines poses against a fixed or jointly optimized Gaussian scene. Following 3DGS~\cite{kerbl2023gaussians}, primitive $i$ has center $\mathbf x_i$, geometric covariance $\mathbf Q_i$, opacity $o_i$, and appearance parameters, collectively denoted by $\Theta$. We model uncertainty in the camera, while the primitive parameters remain deterministic.

Each frame has a nominal world-to-camera pose $\bar{\mathbf T}_k$ and a full positive-semidefinite covariance $\boldsymbol\Sigma_{\xi,k}$ for a local left perturbation:
\begin{equation}
 \mathbf T_k=\exp(\widehat{\delta\boldsymbol\xi_k})\bar{\mathbf T}_k,
 \qquad
 \delta\boldsymbol\xi_k\sim\mathcal N(\mathbf0,\boldsymbol\Sigma_{\xi,k}).
 \label{eq:camera_distributions}
\end{equation}
Here $\delta\boldsymbol\xi_k=(\delta\boldsymbol\rho_k^\top,\delta\boldsymbol\phi_k^\top)^\top$ contains translation and rotation, and $\widehat{\cdot}$ maps it to $\mathfrak{se}(3)$. Both the nominal pose and covariance are optimized.

Let $\bar{\mathbf v}_{k,i}=\bar{\mathbf R}_k\mathbf x_i+\bar{\mathbf t}_k$ and $\bar{\mathbf p}_{k,i}=\pi(\bar{\mathbf v}_{k,i})$, with intrinsics fixed for this derivation. Linearizing projection gives a Gaussian center distribution:
\begin{equation}
 \begin{aligned}
 \mathbf p_{k,i}&\approx\bar{\mathbf p}_{k,i}
   +\mathbf J_{\xi,k,i}\delta\boldsymbol\xi_k,\\
 \mathbf p_{k,i}&\sim\mathcal N(\bar{\mathbf p}_{k,i},\mathbf U_{k,i}),\qquad
 \mathbf U_{k,i}=\mathbf J_{\xi,k,i}\boldsymbol\Sigma_{\xi,k}\mathbf J_{\xi,k,i}^{\top}.
 \end{aligned}
 \label{eq:projected_covariance}
\end{equation}
The Jacobian depends on depth and image position, so one camera covariance induces different anisotropic displacements across primitives. Appendix~\ref{app:pose_projection} derives it explicitly. The same propagation applies to uncertain intrinsics; assuming independent intrinsic and extrinsic perturbations makes their projected covariance contributions additive. Appendix~\ref{app:intrinsics} develops focal length as an example.

\subsection{Marginal coverage and compositing}
\label{sec:coverage}
\label{sec:compositing}

Omitting the view index, let $\mathbf S_i\succ0$ be the nominal screen-space footprint covariance, distinct from center uncertainty $\mathbf U_i$. At pixel $\mathbf u$, define a coverage event
\begin{equation}
 \begin{aligned}
 V_i\mid\mathbf p_i&\sim\operatorname{Bernoulli}(g_i(\mathbf u,\mathbf p_i)),\\
 g_i(\mathbf u,\mathbf p_i)&=\exp\!\left[-\frac12
 (\mathbf u-\mathbf p_i)^\top\mathbf S_i^{-1}(\mathbf u-\mathbf p_i)\right].
 \end{aligned}
 \label{eq:conditional_coverage}
\end{equation}
Integrating over the center distribution yields
\begin{equation}
 \begin{aligned}
 q_i(\mathbf u)&=\mathbb E_{\mathbf p_i}[g_i(\mathbf u,\mathbf p_i)]\\
 &=\sqrt{\frac{\det\mathbf S_i}{\det\mathbf B_i}}\,
 \exp\!\left(-\frac12\mathbf r_i^\top\mathbf B_i^{-1}\mathbf r_i\right),\\
 \mathbf B_i&=\mathbf S_i+\mathbf U_i,\qquad
 \mathbf r_i=\mathbf u-\bar{\mathbf p}_i.
 \end{aligned}
 \label{eq:marginal_coverage}
\end{equation}
The covariance sum broadens coverage, while the determinant ratio lowers its peak and preserves integrated kernel mass (Fig.~\ref{fig:motivation_schematic}, top right). Appendix~\ref{app:coverage} gives the Gaussian integral and its derivatives. These derivatives explain how uncertainty can increase coverage away from the nominal center and helps alignment.

We introduce Bernoulli coverage to simplify computation: its first and second moments share the same marginal kernel. Appendix~\ref{app:continuous_coverage} derives the continuous alternative.

Marginalization gives $V_i\sim\operatorname{Bernoulli}(q_i)$, so camera uncertainty enters compositing through $q_i$. We hold footprints, colors, candidate membership, and depth order at their nominal values within marginalization, and approximate the joint coverage law by independent marginals, discarding shared-camera correlations. With deterministic opacity $o_i$, the random blending coefficient is $\alpha_i=o_iV_i$. Its first and second moments are
\begin{equation}
 a_i:=\mathbb E[\alpha_i]=o_iq_i,\qquad
 b_i:=\mathbb E[\alpha_i^2]=o_i^2q_i.
 \label{eq:alpha_moments}
\end{equation}
Since $V_i^2=V_i$, the blending coefficient has variance
$b_i-a_i^2=o_i^2q_i(1-q_i)$, which propagates through alpha compositing
to the rendered color variance.

Index primitives from near to far. For one color channel (index omitted), random alpha compositing is
\begin{equation}
 Y_i=\alpha_i c_i+(1-\alpha_i)Y_{i+1},\qquad
 Y_{N+1}=c_{\mathrm{bg}}.
 \label{eq:random_compositing}
\end{equation}
Under independent coverage, $\alpha_i$ is independent of the accumulated color $Y_{i+1}$. Thus the first moment $\mu_i=\mathbb E[Y_i]$ and raw second moment $m_i^{(2)}=\mathbb E[Y_i^2]$ admit the closed recurrences
\begin{equation}
 \begin{aligned}
 \mu_i&=a_ic_i+(1-a_i)\mu_{i+1},\\
 m_i^{(2)}&=b_ic_i^2+2(a_i-b_i)c_i\mu_{i+1}\\
 &\quad+(1-2a_i+b_i)m_{i+1}^{(2)}.
 \end{aligned}
 \label{eq:color_moments}
\end{equation}
Starting from $\mu_{N+1}=c_{\mathrm{bg}}$ and $m_{N+1}^{(2)}=c_{\mathrm{bg}}^2$, a back-to-front pass yields the pixel mean $\mu=\mu_1$ and variance $v=m_1^{(2)}-\mu_1^2$. The mean equals ordinary alpha blending with coefficients $a_i=o_iq_i$ and recovers the standard rendering as $\mathbf U_i\to0$. Appendix~\ref{app:compositing} provides the derivation, front-to-back mean, and equivalent variance recurrence.

\subsection{Optimization objectives}
\label{sec:objectives}

The rendered moments in Eq.~\eqref{eq:color_moments} support a
channelwise Gaussian observation model,
$I_{k,\ell}^\star(\mathbf u)\sim
\mathcal N(\mu_{k,\ell}(\mathbf u),\widetilde v_{k,\ell}(\mathbf u))$,
where $\widetilde v=v+\epsilon$ and $\epsilon>0$ ensures numerical
stability. Omitting constants, the negative log-likelihood is
\begin{equation}
 \mathcal L_{\mathrm{NLL}}=\frac12\sum_{k,\mathbf u,\ell}
 \left[
 \frac{(I_{k,\ell}^\star-\mu_{k,\ell})^2}{\widetilde v_{k,\ell}}
 +\log\widetilde v_{k,\ell}
 \right].
 \label{eq:camera_nll}
\end{equation}
Appendix~\ref{app:objectives} provides the derivation.

Optimizing camera means and covariances allows the smoothing induced
by probabilistic projection to adapt without a prescribed schedule
(Fig.~\ref{fig:motivation_schematic}, bottom).
Uncertainty can expand under misalignment to support pose correction
and contract as alignment improves; it can also remain elevated when
residual errors or blurred observations favor a broader rendering
response.

The same adaptive behavior is also observed with the standard
L1--SSIM reconstruction objective used in Gaussian splatting:
\begin{equation}
 \begin{aligned}
 \mathcal L_{\mathrm{photo}}=\sum_k\bigl[
 &\lambda_1\|\boldsymbol\mu_k-I_k^\star\|_1\\
 &+\lambda_s(1-\operatorname{SSIM}(\boldsymbol\mu_k,I_k^\star))
 \bigr].
 \end{aligned}
 \label{eq:joint_objective}
\end{equation}
Although this objective contains no explicit variance weighting,
camera uncertainty affects the mean image through the marginal
coverage probabilities $q_i$. Broadening coverage can reduce the image residuals under misalignment, whereas excessive smoothing suppresses details once alignment is recovered. Thus, the mean-image objective alone can drive adaptive uncertainty, with its evolution determined by the image residuals.

Since L1--SSIM requires only the mean rendering, it avoids computing variance. We therefore recommend it for reconstruction tasks that do not require variance images.

\paragraph{Connection to camera motion blur.}
For a static scene with a global shutter and linear radiometric response, a blurred observation integrates sharp renderings over the exposure:
\begin{equation}
\begin{aligned}
I_k^{\mathrm{blur}}(u)
&= \int_{t_0}^{t_1}
w_k(t)\,R(\Theta,T_k(t))(u)\,\mathrm{d}t \\
&= \mathbb{E}_{T\sim P_k^{\mathrm{exp}}}
\bigl[R(\Theta,T)(u)\bigr],
\end{aligned}
\label{eq:motion_blur}
\end{equation}
where $R$ denotes sharp rendering, $w_k(t)$ is a normalized
nonnegative exposure weight, and $P_k^{\mathrm{exp}}$ is the
pose distribution induced by the exposure trajectory.
ProbProj approximates this distributional view through a local
Gaussian pose model and factorized coverage, allowing camera
uncertainty to accommodate blurred observations without explicitly
recovering the exposure trajectory. The full derivation is given in
Appendix~\ref{app:motion_blur}.

\subsection{Integration into reconstruction pipelines}
\label{sec:pipeline_integration}

\paragraph{Motion-guided initialization.}
Although camera uncertainty adapts automatically, reaching a suitable scale can consume several iterations before rapid pose correction begins, as illustrated in Sec.~\ref{sec:adaptive_camera_experiment}.
A suitable initialization is therefore useful under a limited tracking budget.
For incremental tracking, we initialize the covariance scale using the magnitude of the preceding relative camera motion.

\paragraph{New-frame warm-up.}
Before an incoming frame updates the global scene, we refine its pose and covariance against the frozen scene with densification suspended. This provides an alignment opportunity before scene updates can absorb camera errors.

%% file: probproj_experiments.tex
\providecommand{\probprojTODO}[1]{\textbf{[TODO: #1]}}

\section{Experiments}
\label{sec:experiments}

\subsection{Experimental setup}
\label{sec:experimental_setup}

\paragraph{Datasets.}
We evaluate on eight scenes from three datasets: \textit{fr1/desk}, \textit{fr2/xyz}, and \textit{fr3/long\_office\_household} from TUM RGB-D~\cite{sturm2012benchmark}; \textit{bonsai}, \textit{counter}, and \textit{garden} from Mip-NeRF 360~\cite{barron2022mipnerf360}; and \textit{train} and \textit{truck} from Tanks \& Temples~\cite{knapitsch2017tanks}. For TUM, we use only RGB observations from the keyframe sequences provided by On-the-fly NVS~\cite{meuleman2025onthefly}, rather than the full original sequences.

\paragraph{Baselines.}
We evaluate ProbProj in On-the-fly NVS~\cite{meuleman2025onthefly}, CF-3DGS~\cite{fu2024colmapfree}, and a VGGT-initialized LiteGS pipeline, denoted VGGT+LiteGS~\cite{wang2025vggt,liao2025litegs}.
The first two are incremental reconstruction pipelines. We construct the third by combining VGGT camera and geometry initialization with LiteGS-based scene optimization and camera refinement. 

On our sequences with larger inter-frame motions, the original CF-3DGS often fails at the first pairwise tracking step. We therefore use MoGe-3~\cite{kong2026moge} for monocular depth estimation and enable depth supervision with a weight of 0.1 in all CF-3DGS experiments, with and without ProbProj. Since accumulated tracking errors can still cause long-sequence collapse, we additionally evaluate 32-frame prefixes and use them for component ablations. CF-3DGS's local and global stages allow us to assess ProbProj's contributions at both levels.

In our experiments, lens distortion and pronounced black image borders in TUM prevent VGGT from successfully initializing all selected scenes. We therefore omit VGGT+LiteGS from the TUM evaluation and report its results only on Mip-NeRF 360 and Tanks \& Temples.
Each comparison pairs a baseline with its ProbProj-augmented counterpart, following the corresponding pipeline's reconstruction procedure.

\paragraph{Evaluation.}
We report PSNR, SSIM~\cite{wang2004ssim}, and LPIPS~\cite{zhang2018perceptual} for novel view synthesis, and the root mean squared APE, translational RPE$_t$, and rotational RPE$_r$ for camera pose estimation. Pose errors are evaluated over all reference-matched keyframes after a single global Sim(3) alignment per scene~\cite{umeyama1991least}, using official ground-truth poses for TUM and COLMAP poses for Mip-NeRF 360 and Tanks \& Temples. APE and RPE$_t$ are measured in meters for TUM and in COLMAP scene units otherwise; RPE$_r$ is measured in degrees. In incremental reconstruction, we follow On-the-fly NVS~\cite{meuleman2025onthefly}: test frames participate in pose optimization during training but do not update the scene representation.

\paragraph{Implementation details.}
The pose learning rate is 0.01 and the uncertainty-parameter learning rate is 0.1. The uncertainty parameters ($\sigma$) use a Softplus activation, and pose covariances are initialized as $\boldsymbol\Sigma_{\xi,k}=10^{-5}\mathbf I_6$. All experiments use the L1--SSIM loss, and all Gaussian representations use view-independent colors without spherical harmonics. For incremental reconstruction, we introduce the new-frame warm-up described in Sec. 4.4. On-the-fly NVS has relatively small initialization errors, so we use 10 warm-up steps. CF-3DGS maintains local and global Gaussian models: the local model estimates the relative pose between consecutive frames through pairwise tracking, after which the new frame is registered to the global model for further optimization. We enable ProbProj camera optimization in both stages and add a warm-up stage before the new frame updates the global model. Since poses initialized by pairwise tracking can have substantial errors, we use 1000 warm-up steps for global-model registration. 

\subsection{Novel view synthesis and camera pose estimation}
\label{sec:main_reconstruction}

Table~\ref{tab:main_reconstruction} combines the full-sequence results of all three pipelines in one comparison.
The separate CF-3DGS short-sequence evaluation is reported in Table~\ref{tab:cf_short_sequence}.

\begin{table}[t]
\centering
\footnotesize
\setlength{\tabcolsep}{2pt}
\renewcommand{\arraystretch}{1.05}
\caption{Quantitative comparison of novel view synthesis and camera pose estimation across three pipelines, with and without ProbProj.}
\label{tab:main_reconstruction}
\begin{tabular*}{\columnwidth}{@{\extracolsep{\fill}}lrrrrrr@{}}
\toprule
Method & PSNR$\uparrow$ & SSIM$\uparrow$ & LPIPS$\downarrow$ & APE$\downarrow$ & RPE$_t\downarrow$ & RPE$_r\downarrow$ \\
\midrule
\multicolumn{7}{@{}l@{}}{\textit{TUM (translation: m)}} \\
On-the-fly NVS & 25.83 & 0.864 & 0.192 & 0.3243 & 0.0177 & 0.760 \\
\hspace*{0.8em}+ ProbProj & \textbf{26.44} & \textbf{0.876} & \textbf{0.178} & \textbf{0.1702} & \textbf{0.0125} & \textbf{0.586} \\
\addlinespace[2pt]
CF-3DGS & 10.66 & 0.474 & 0.536 & 0.5906 & 0.0349 & 2.118 \\
\hspace*{0.8em}+ ProbProj & \textbf{11.94} & \textbf{0.514} & \textbf{0.499} & \textbf{0.4140} & \textbf{0.0316} & \textbf{1.166} \\
\midrule
\multicolumn{7}{@{}l@{}}{\textit{Mip-NeRF 360 (translation: COLMAP scene units)}} \\
On-the-fly NVS & 24.85 & \textbf{0.788} & \textbf{0.290} & 0.1537 & 0.0388 & 0.552 \\
\hspace*{0.8em}+ ProbProj & \textbf{24.87} & 0.777 & 0.309 & \textbf{0.1160} & \textbf{0.0387} & \textbf{0.526} \\
\addlinespace[2pt]
CF-3DGS & 13.64 & 0.362 & 0.600 & 1.9516 & 0.3398 & 4.697 \\
\hspace*{0.8em}+ ProbProj & \textbf{14.85} & \textbf{0.404} & \textbf{0.587} & \textbf{1.8443} & \textbf{0.3288} & \textbf{3.090} \\
\addlinespace[2pt]
VGGT+LiteGS & 26.83 & 0.837 & 0.216 & 0.0440 & 0.0304 & 0.078 \\
\hspace*{0.8em}+ ProbProj & \textbf{27.58} & \textbf{0.852} & \textbf{0.211} & \textbf{0.0426} & \textbf{0.0298} & \textbf{0.070} \\
\midrule
\multicolumn{7}{@{}l@{}}{\textit{Tanks \& Temples (translation: COLMAP scene units)}} \\
On-the-fly NVS & 20.79 & \textbf{0.728} & \textbf{0.267} & \textbf{0.2176} & 0.0681 & \textbf{0.699} \\
\hspace*{0.8em}+ ProbProj & \textbf{21.15} & \textbf{0.728} & 0.285 & 0.2251 & \textbf{0.0637} & 0.723 \\
\addlinespace[2pt]
CF-3DGS & 12.52 & 0.371 & 0.603 & 3.3548 & 0.2385 & 5.298 \\
\hspace*{0.8em}+ ProbProj & \textbf{12.78} & \textbf{0.384} & \textbf{0.574} & \textbf{2.9527} & \textbf{0.1611} & \textbf{3.110} \\
\addlinespace[2pt]
VGGT+LiteGS & 20.90 & 0.731 & \textbf{0.250} & 0.0569 & 0.0309 & 0.429 \\
\hspace*{0.8em}+ ProbProj & \textbf{21.23} & \textbf{0.743} & 0.264 & \textbf{0.0562} & \textbf{0.0294} & \textbf{0.402} \\
\bottomrule
\end{tabular*}
\end{table}

\paragraph{Refinement after feed-forward initialization.}
ProbProj further improves novel view synthesis quality and pose accuracy through joint camera and scene refinement with LiteGS after VGGT initialization.
It increases PSNR and SSIM on all five evaluated scenes, yielding mean PSNR gains of 0.75\,dB on Mip-NeRF 360 and 0.33\,dB on Tanks \& Temples.
On \textit{Bonsai}, PSNR rises from 28.28 to 30.06\,dB, a gain of 1.78\,dB.
Mean APE and both relative pose errors also decrease on both datasets (Table~\ref{tab:main_reconstruction}).
These results demonstrate that probabilistic camera refinement complements feed-forward geometric predictions, translating learned initialization into improved pose accuracy and novel view synthesis quality.

\begin{figure}[t]
\centering
\includegraphics[width=\columnwidth]{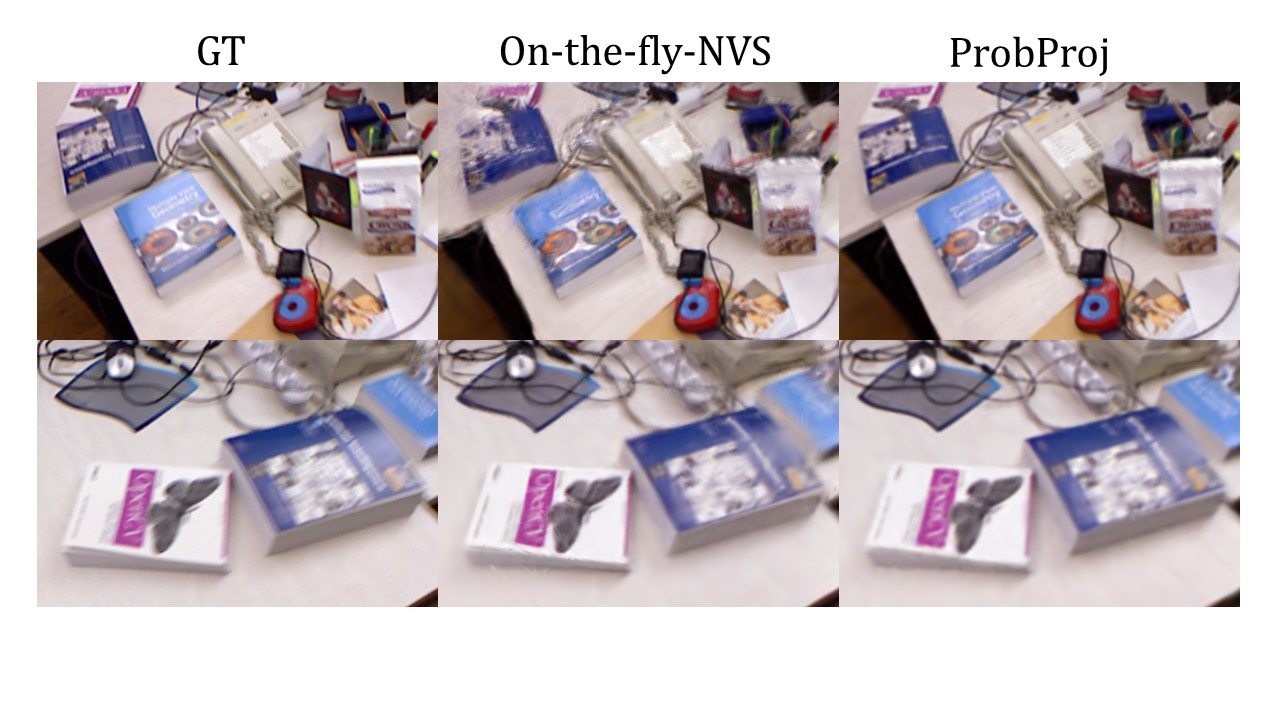}
\caption{\textbf{Sharp and motion-blurred views on TUM desk.}
Rows show sharp (top) and blurred (bottom) observations; columns show GT, On-the-fly NVS, and ProbProj.
ProbProj better preserves structure in the sharp view while matching the blurred observation.}
\label{fig:blur_comparison}
\end{figure}

\paragraph{COLMAP-free incremental reconstruction.}
ProbProj also improves camera pose estimation in COLMAP-free incremental reconstruction, with accompanying gains in novel view synthesis quality.
For On-the-fly NVS, it reduces APE by 47.5\% on TUM and 24.5\% on Mip-NeRF 360, while increasing the mean PSNR on all three datasets (Table~\ref{tab:main_reconstruction}).
These results demonstrate that probabilistic projection strengthens camera refinement within an existing incremental reconstruction pipeline.
The PSNR gain for On-the-fly NVS is larger on TUM, reaching 0.61\,dB on average.
On the motion-blurred \textit{desk} sequence, PSNR increases from 24.71 to 26.31\,dB.
This gain is consistent with the compatibility of probabilistic camera modeling with motion blur: the expected rendering incorporates the effect of a distribution of camera poses, providing a way to match blurred observations within the same rendering framework.
Figure~\ref{fig:blur_comparison} compares a sharp view (top row) and a motion-blurred view (bottom row) from \textit{desk}. The qualitative comparison further suggests that camera uncertainty helps accommodate blurred observations.

In CF-3DGS, ProbProj substantially improves pose accuracy, although accumulated tracking errors still lead to reconstruction collapse on long sequences.

\paragraph{CF-3DGS short-sequence analysis.}
Under the 32-frame protocol, ProbProj improves all three novel view synthesis metrics and reduces APE and translational RPE across all five scenes (Table~\ref{tab:cf_short_sequence}), with PSNR gains of 2.25--4.72\,dB.
Scenes with larger inter-frame pose changes, such as \textit{Garden}, \textit{Train}, and \textit{Truck}, are particularly challenging for CF-3DGS, leading to large pose errors in the baseline.
ProbProj substantially reduces these errors: APE decreases from 2.9452 to 0.2128 on \textit{Garden}, from 0.5090 to 0.0224 on \textit{Train}, and from 0.5901 to 0.0170 on \textit{Truck}.
These pose improvements accompany better novel view synthesis, with PSNR increasing from 13.99 to 18.70\,dB on \textit{Garden}, demonstrating improved robustness to large inter-frame motions. 
The relatively low PSNR on \textit{Train} stems from large inter-frame pose changes that outpace densification, leaving holes in the rendered views. Figure~\ref{fig:cf_qualitative} shows reduced ghosting and better-preserved scene structure on Train and Truck.
The contributions of individual components are examined in Sec.~\ref{sec:ablations}.

\begin{table}[t]
\centering
\footnotesize
\setlength{\tabcolsep}{1.5pt}
\renewcommand{\arraystretch}{1.05}
\caption{Quantitative comparison of novel view synthesis and camera pose estimation for CF-3DGS with and without ProbProj on 32-frame sequences.}
\label{tab:cf_short_sequence}
\begin{tabular*}{\columnwidth}{@{\extracolsep{\fill}}llrrrrrr@{}}
\toprule
Scene & Method & PSNR$\uparrow$ & SSIM$\uparrow$ & LPIPS$\downarrow$ & APE$\downarrow$ & RPE$_t\downarrow$ & RPE$_r\downarrow$ \\
\midrule
\multicolumn{8}{@{}l@{}}{\textit{Mip-NeRF 360}} \\
Bonsai & CF-3DGS & 16.83 & 0.538 & 0.472 & 0.3404 & 0.1474 & 1.373 \\
 & + ProbProj & \textbf{20.07} & \textbf{0.693} & \textbf{0.346} & \textbf{0.0344} & \textbf{0.0212} & \textbf{0.767} \\
\addlinespace[2pt]
Counter & CF-3DGS & 19.17 & 0.575 & 0.427 & 0.0854 & 0.0249 & \textbf{0.377} \\
 & + ProbProj & \textbf{21.42} & \textbf{0.748} & \textbf{0.288} & \textbf{0.0367} & \textbf{0.0181} & 0.429 \\
\addlinespace[2pt]
Garden & CF-3DGS & 13.99 & 0.166 & 0.593 & 2.9452 & 0.7300 & 10.704 \\
 & + ProbProj & \textbf{18.70} & \textbf{0.433} & \textbf{0.465} & \textbf{0.2128} & \textbf{0.1468} & \textbf{2.253} \\
\midrule
\multicolumn{8}{@{}l@{}}{\textit{Tanks \& Temples}} \\
Train & CF-3DGS & 11.67 & 0.402 & 0.530 & 0.5090 & 0.1790 & 6.146 \\
 & + ProbProj & \textbf{14.44} & \textbf{0.732} & \textbf{0.270} & \textbf{0.0224} & \textbf{0.0074} & \textbf{0.180} \\
\addlinespace[2pt]
Truck & CF-3DGS & 16.57 & 0.533 & 0.406 & 0.5901 & 0.1445 & 3.787 \\
 & + ProbProj & \textbf{20.37} & \textbf{0.789} & \textbf{0.197} & \textbf{0.0170} & \textbf{0.0044} & \textbf{0.065} \\
\bottomrule
\end{tabular*}
\end{table}

\begin{figure}[t]
    \centering
    \setlength{\tabcolsep}{1pt}
    \begin{tabular}{@{}ccc@{}}
        \small GT & \small CF-3DGS & \small +ProbProj \\[2pt]
        \includegraphics[width=0.325\linewidth]{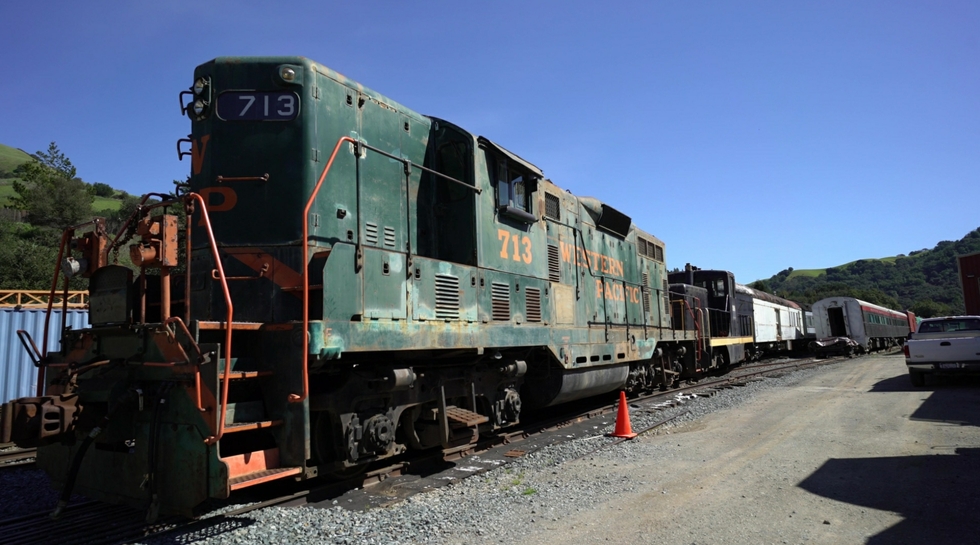} &
        \includegraphics[width=0.325\linewidth]{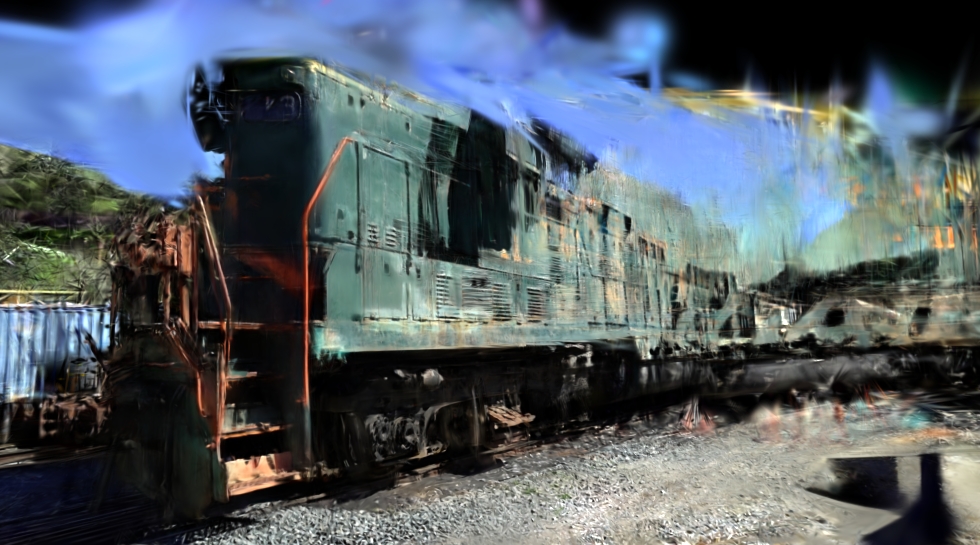} &
        \includegraphics[width=0.325\linewidth]{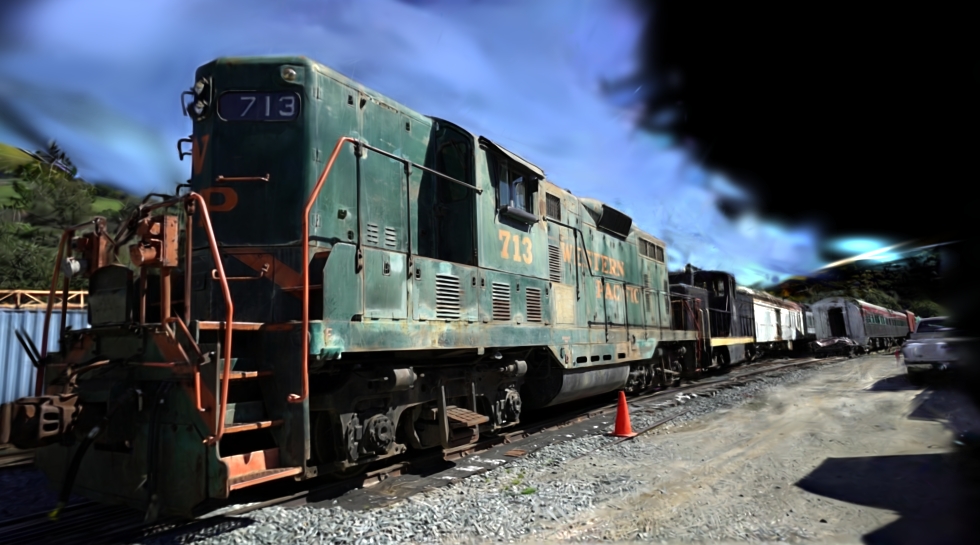} \\[1pt]
        \includegraphics[width=0.325\linewidth]{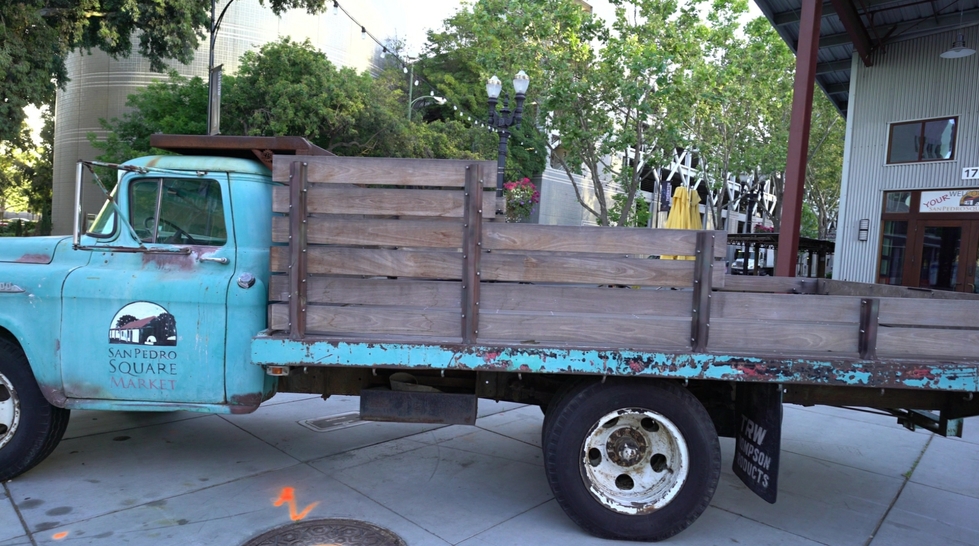} &
        \includegraphics[width=0.325\linewidth]{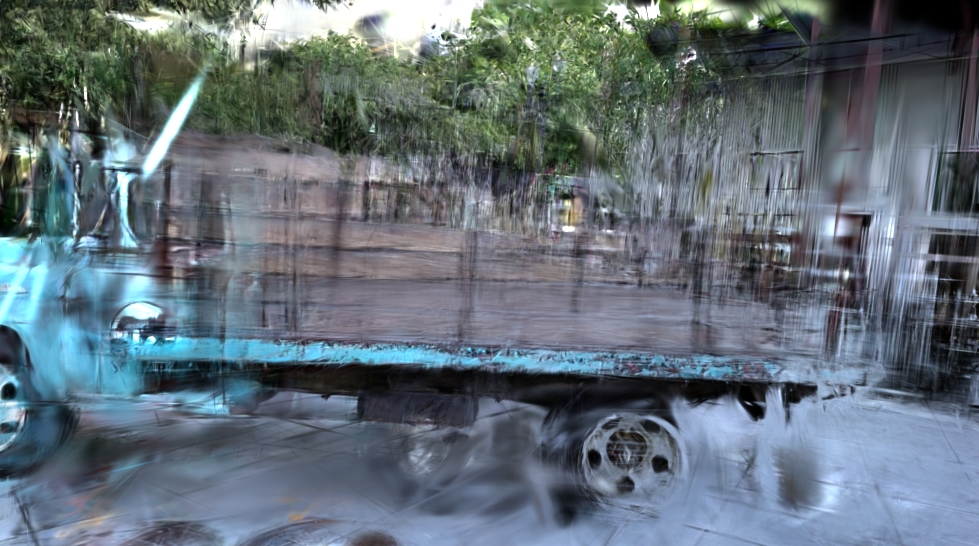} &
        \includegraphics[width=0.325\linewidth]{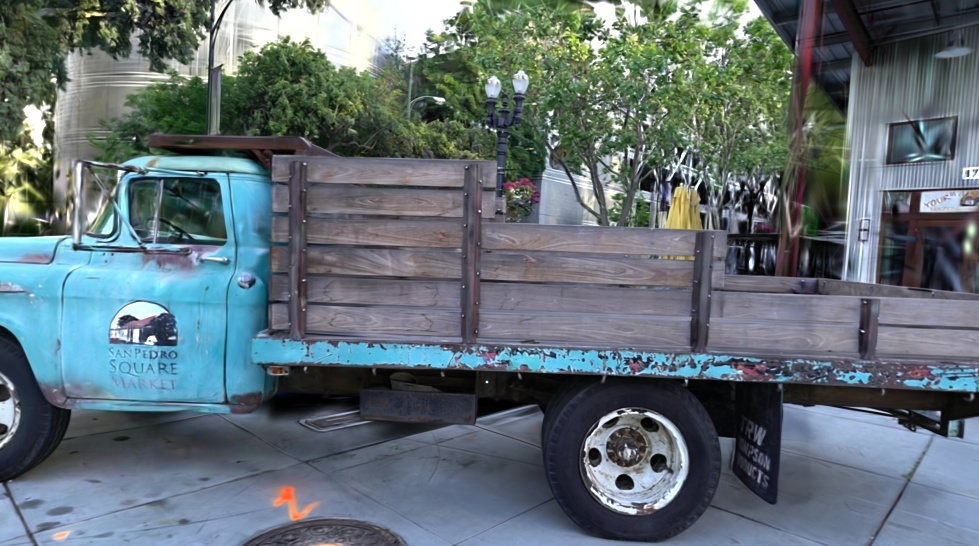}
    \end{tabular}
    \caption{\textbf{Qualitative comparison on 32-frame CF-3DGS reconstructions.}
    Rows show Train (top) and Truck (bottom).
    ProbProj reduces ghosting and structural distortions,
    while some missing regions remain on Train.}
    \label{fig:cf_qualitative}
\end{figure}

\subsection{Adaptive camera optimization under perturbations}
\label{sec:adaptive_camera_experiment}
\begin{figure*}[t]
\centering
\includegraphics[width=\textwidth]{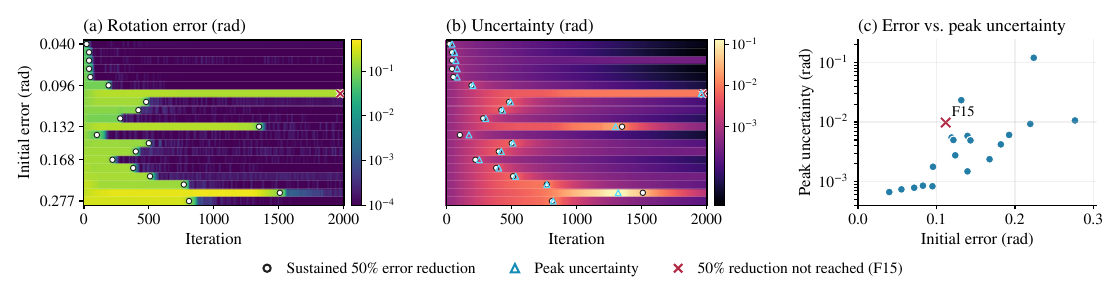}
\caption{\textbf{Adaptive rotation uncertainty on Garden.} (a,b) Rotation error $\|\boldsymbol\phi\|_2$ and uncertainty $u_R=\sqrt{\operatorname{tr}(\boldsymbol\Sigma_{\phi\phi})}$ for 20 frames, ordered by initial error; selected row labels show initial errors. Colors are logarithmic, with error display clipped below $10^{-4}$\,rad. Circles mark sustained 50\% error reduction over five samples (40 iterations); triangles mark peak uncertainty. (c) Initial error versus peak uncertainty (Spearman correlation 0.74); F15 does not reach the half-error event.}
\label{fig:adaptive_rotation_uncertainty}
\end{figure*}

To examine the adaptive process illustrated in Fig.~\ref{fig:motivation_schematic} (bottom), we start from a pretrained Gaussian reconstruction of \textit{garden} and perturb the reference camera rotations of 20 frames. We keep the Gaussian scene parameters fixed and optimize only the camera poses and their uncertainty. For each frame, we independently sample the initial rotational
perturbation as $\boldsymbol\phi^{(0)}\sim\mathcal{N}(\mathbf{0},0.1^2\mathbf{I}_3)$ and apply it through the exponential map. We then optimize the rotation increments $\boldsymbol\phi$ and diagonal rotational covariances $\boldsymbol\Sigma_{\phi\phi}$, keeping the scene representation and translation fixed. Figure~\ref{fig:adaptive_rotation_uncertainty} shows the trajectories of rotation error $\|\boldsymbol\phi\|_2$ and uncertainty $u_R=\sqrt{\operatorname{tr}(\boldsymbol\Sigma_{\phi\phi})}$, ordered by initial rotation error.

Under large misalignment, a substantial portion of the optimization can be spent expanding uncertainty, with little initial reduction in rotation error.
Once uncertainty reaches a suitable scale, rotation error drops rapidly, followed by a sharp contraction of uncertainty (Fig.~\ref{fig:adaptive_rotation_uncertainty}(a,b)).
This suggests that adapting the uncertainty scale, rather than the subsequent pose correction, accounts for much of the convergence delay in these cases.

Peak uncertainty is positively correlated with the initial rotation perturbation magnitude (Spearman correlation: 0.74; Fig.~\ref{fig:adaptive_rotation_uncertainty}(c)), indicating that larger pose errors require broader smoothing.
The potentially long adaptation phase is a limitation of ProbProj under large perturbations.
This observation motivates initializing uncertainty from an estimate of the pose-error magnitude to shorten this phase and accelerate convergence, as in the motion-guided initialization described in Sec.~\ref{sec:pipeline_integration}.

\subsection{Robustness to pose perturbations}
\label{sec:persistent_pose_experiment}
We compare LiteGS with and without ProbProj on \textit{Bonsai}, \textit{Counter}, and \textit{Garden}, continuing optimization from trained point clouds of approximately 500,000 points for 100 epochs. We perturb the pose of every $s$-th camera, where $s\in\{3,5,7\}$. To simulate persistent pose errors, all pose means remain fixed while scene parameters are optimized; ProbProj additionally learns camera uncertainty. Both variants use identical perturbations and are evaluated by mean PSNR on unperturbed frames immediately neighboring the perturbed views.

\begin{table}[t]
\centering
\footnotesize
\setlength{\tabcolsep}{3pt}
\renewcommand{\arraystretch}{1.1}
\caption{\textbf{Robustness to pose perturbations.} Neighboring-frame PSNR (\mbox{dB}), reported as LiteGS / LiteGS+ProbProj (without / with camera uncertainty). $s$ denotes the perturbation stride; bold marks the better value.}
\label{tab:robustness_neighbors}
\begin{tabular*}{\columnwidth}{@{\extracolsep{\fill}}lccc@{}}
\toprule
Scene & $s=3$ & $s=5$ & $s=7$ \\
\midrule
Bonsai & $31.34\,/\,\mathbf{32.06}$ & $32.26\,/\,\mathbf{32.38}$ & $32.44\,/\,\mathbf{32.49}$ \\
Counter & $28.77\,/\,\mathbf{29.40}$ & $29.35\,/\,\mathbf{29.61}$ & $29.39\,/\,\mathbf{29.61}$ \\
Garden & $26.84\,/\,\mathbf{27.65}$ & $27.66\,/\,\mathbf{27.81}$ & $27.93\,/\,\mathbf{27.96}$ \\
\bottomrule
\end{tabular*}
\end{table}

\begin{figure}[t]
\centering
\includegraphics[width=\columnwidth]{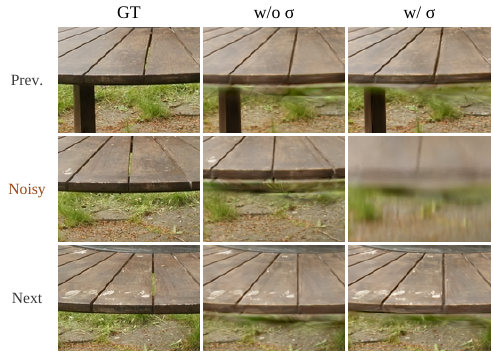}
\caption{\textbf{Robustness to erroneous camera poses.} A pose-perturbed frame (middle row) and its immediate neighbors. Columns: GT, LiteGS without uncertainty, and LiteGS+ProbProj. Uncertainty blurs the erroneous view while reducing ghosting in its neighbors.}
\label{fig:robustness_crops}
\end{figure}

Table~\ref{tab:robustness_neighbors} isolates the effect of camera uncertainty through paired comparisons on the same neighboring frames.
Enabling camera uncertainty increases neighboring-frame PSNR in all nine settings, with paired gains of 0.03--0.81\,dB over the variant without uncertainty.
The consistent benefit across all scenes and strides supports the applicability of ProbProj across different pose-error configurations.

As illustrated in Fig.~\ref{fig:motivation_schematic} (bottom), sustained camera uncertainty suppresses detail in an incorrectly posed view, alleviating the pressure to distort shared geometry and appearance to fit that view.
Figure~\ref{fig:robustness_crops} illustrates this trade-off: enabling uncertainty makes the pose-perturbed frame blurrier while reducing ghosting along the table edge in its immediate neighbors.
Together with the neighboring-frame PSNR gains, this shows that tolerating a poorer fit to an erroneous view helps protect the shared reconstruction when pose correction is unavailable.

\subsection{Ablation studies}
\label{sec:ablations}

\paragraph{Component ablation on CF-3DGS.}

\begin{table*}[t]
    \centering
    \caption{\textbf{CF-3DGS component ablation on 32-frame prefixes.}
    Rows cumulatively add:
    W, deterministic global-model warm-up;
    P, ProbProj in pairwise tracking and warm-up with motion-guided covariance initialization;
    G, joint optimization of global scene parameters and cameras using ProbProj.
    Each cell reports PSNR$\uparrow$ / APE$\downarrow$ /
    RPE$_t$$\downarrow$ / RPE$_r$$\downarrow$.}
    \label{tab:cf_components}
    \setlength{\tabcolsep}{3pt}
    \renewcommand{\arraystretch}{1.08}
    \resizebox{\textwidth}{!}{%
    \begin{tabular}{lccccc}
        \toprule
        & \multicolumn{3}{c}{Mip-NeRF 360}
        & \multicolumn{2}{c}{Tanks \& Temples} \\
        \cmidrule(lr){2-4}
        \cmidrule(lr){5-6}
        Config. & Bonsai & Counter & Garden & Train & Truck \\
        \midrule
        \texttt{Base}
        & 16.83 / 0.340 / 0.147 / 1.37
        & 19.17 / 0.085 / 0.025 / \textbf{0.38}
        & 13.99 / 2.945 / 0.730 / 10.70
        & 11.67 / 0.509 / 0.179 / 6.15
        & 16.57 / 0.590 / 0.144 / 3.79 \\
    
        \texttt{+W}
        & 17.88 / 0.271 / 0.103 / 1.22
        & 20.70 / 0.038 / \textbf{0.018} / 0.39
        & 13.90 / 2.923 / 0.720 / 10.61
        & 12.27 / 0.327 / 0.138 / 6.26
        & 17.94 / 0.590 / 0.151 / 2.72 \\
    
        \texttt{+P}
        & 18.23 / 0.129 / 0.051 / \textbf{0.41}
        & 20.60 / \textbf{0.037} / 0.020 / 0.41
        & 17.06 / 0.389 / 0.205 / 3.27
        & 13.68 / 0.026 / 0.010 / 0.24
        & 19.86 / 0.028 / 0.009 / \textbf{0.07} \\
    
        \texttt{+G}
        & \textbf{20.07} / \textbf{0.034} / \textbf{0.021} / 0.77
        & \textbf{21.42} / \textbf{0.037} / \textbf{0.018} / 0.43
        & \textbf{18.70} / \textbf{0.213} / \textbf{0.147} / \textbf{2.25}
        & \textbf{14.44} / \textbf{0.022} / \textbf{0.007} / \textbf{0.18}
        & \textbf{20.37} / \textbf{0.017} / \textbf{0.004} / \textbf{0.07} \\
        \bottomrule
    \end{tabular}
    }
\end{table*}

We evaluate cumulative components under the 32-frame protocol with common pseudo-depth supervision (Table~\ref{tab:cf_components}).
Starting from \texttt{Base}, we add deterministic pose warm-up against the frozen global model (\texttt{+W}), then enable
ProbProj in pairwise tracking and warm-up(\texttt{+P}). Finally, \texttt{+G} enables joint optimization of global scene
parameters, camera poses, and camera uncertainty using ProbProj. Before \texttt{+G}, global scene updates keep camera poses fixed.

Deterministic warm-up provides partial improvements, increasing PSNR in four of five scenes by an average of 0.89\,dB across
all five, but leaves large pose errors on Garden and Truck. Introducing ProbProj into tracking and warm-up substantially
reduces these errors: APE decreases from 2.9234 to 0.3895 on Garden and from 0.5904 to 0.028 on Truck. Global joint optimization with ProbProj further improves PSNR, APE, and translational RPE across all five scenes. Together, the ProbProj alignment and joint-refinement stages provide an additional mean PSNR gain of 2.46\,dB over deterministic warm-up, accounting for most of the overall
reconstruction improvement.

\section{Conclusion}
\label{sec:conclusion}

We presented ProbProj, a probabilistic projection framework for adaptive camera optimization in Gaussian splatting. By propagating learnable camera uncertainty into projected Gaussian footprints, ProbProj enables geometrically structured smoothing that adapts during optimization. This supports camera alignment under large initialization errors and reduces the impact of persistently misaligned observations on the shared scene. Experiments across incremental and feed-forward-initialized reconstruction pipelines demonstrate improvements in novel-view synthesis and camera pose estimation. While large errors can require additional iterations for uncertainty adaptation, motion-guided initialization helps reduce this overhead. These results highlight learnable camera distributions as a practical mechanism for robust rendering-based reconstruction.

%% file: probproj_appendix.tex
\numberwithin{equation}{section}

\section{Alignment-gradient analysis}
\label{app:alignment}

\subsection{Integrated error of two displaced Gaussians}

We isolate positional alignment with two one-dimensional signals of identical width $s>0$:
\begin{equation}
 \begin{aligned}
 I(u)&=A\exp\!\left[-\frac{(u-p)^2}{2s^2}\right],\\
 I^\star(u)&=A^\star\exp\!\left[-\frac{(u-p^\star)^2}{2s^2}\right],\\
 d&=p-p^\star,\qquad A,A^\star>0.
 \end{aligned}
 \label{eq:toy_signals}
\end{equation}
The analysis uses squared error over the entire continuous line, without occlusion, other primitives, or image boundaries:
\begin{equation}
 \begin{aligned}
 \mathcal L_{\mathrm{1D}}
 &=\frac12\int_{\mathbb R}(I(u)-I^\star(u))^2\,du\\
 &=\frac12\left[
 \int I(u)^2\,du+\int I^\star(u)^2\,du
 -2\int I(u)I^\star(u)\,du\right].
 \end{aligned}
 \label{eq:app_toy_expansion}
\end{equation}
The first two integrals follow from a change of variable:
\begin{equation}
 \begin{aligned}
 \int_{\mathbb R} I(u)^2\,du
 &=A^2\int_{\mathbb R}\exp\!\left[-\frac{(u-p)^2}{s^2}\right]du\\
 &=A^2s\int_{\mathbb R}e^{-z^2}\,dz
 =A^2s\sqrt{\pi},\\
 \int_{\mathbb R} I^\star(u)^2\,du&=(A^\star)^2s\sqrt{\pi}.
 \end{aligned}
\end{equation}
For the cross term, write $m=(p+p^\star)/2$ and complete the square:
\begin{equation}
 (u-p)^2+(u-p^\star)^2=2(u-m)^2+\frac{d^2}{2}.
\end{equation}
Consequently,
\begin{equation}
 \begin{aligned}
 \int_{\mathbb R} I(u)I^\star(u)\,du
 &=AA^\star e^{-d^2/(4s^2)}
   \int_{\mathbb R}e^{-(u-m)^2/s^2}\,du\\
 &=AA^\star s\sqrt{\pi}\,e^{-d^2/(4s^2)}.
 \end{aligned}
\end{equation}
Substituting these three integrals yields
\begin{equation}
 \mathcal L_{\mathrm{1D}}
 =\frac{\sqrt{\pi}s}{2}
 \left[A^2+(A^\star)^2-2AA^\star e^{-d^2/(4s^2)}\right].
 \label{eq:toy_loss}
\end{equation}

\subsection{Center and amplitude derivatives}

Since $\partial d/\partial p=1$,
\begin{equation}
 \frac{\partial}{\partial p}e^{-d^2/(4s^2)}
 =-\frac{d}{2s^2}e^{-d^2/(4s^2)}.
\end{equation}
Differentiating Eq.~\eqref{eq:toy_loss} then gives
\begin{equation}
 \begin{aligned}
 \frac{\partial\mathcal L_{\mathrm{1D}}}{\partial p}
 &=\frac{\sqrt{\pi}s}{2}(-2AA^\star)
   \left(-\frac{d}{2s^2}\right)e^{-d^2/(4s^2)}\\
 &=\frac{\sqrt{\pi}AA^\star}{2s}\,
   d\,e^{-d^2/(4s^2)},\\
 \frac{\partial\mathcal L_{\mathrm{1D}}}{\partial A}
 &=\frac{\sqrt{\pi}s}{2}
   \left[2A-2A^\star e^{-d^2/(4s^2)}\right]\\
 &=\sqrt{\pi}s\left[A-A^\star e^{-d^2/(4s^2)}\right].
 \end{aligned}
 \label{eq:app_toy_gradient_steps}
\end{equation}
These are the derivatives reported in Eq.~\eqref{eq:toy_gradients}. Their large-displacement limits are
\begin{equation}
 \lim_{|d|\to\infty}\frac{\partial\mathcal L_{\mathrm{1D}}}{\partial p}=0,
 \qquad
 \lim_{|d|\to\infty}\frac{\partial\mathcal L_{\mathrm{1D}}}{\partial A}
 =\sqrt{\pi}sA.
\end{equation}
Thus, at large displacements relative to the Gaussian width, gradient
descent can still reduce the amplitude of the misplaced Gaussian
while receiving little signal to correct its center.

\subsection{Camera gradients and the real-scene diagnostic}
\label{app:gradient_diagnostic}

For camera parameters $\boldsymbol\theta$, the chain rule gives the projected-center contribution
\begin{equation}
 \left.\nabla_{\boldsymbol\theta}\mathcal L\right|_{\mathrm{centers}}
 =\sum_i
 \left(\frac{\partial\mathbf p_i}{\partial\boldsymbol\theta}\right)^\top
 \nabla_{\mathbf p_i}\mathcal L.
 \label{eq:camera_gradient_path}
\end{equation}
The full renderer also depends on footprint shape and view-dependent appearance. Center contributions are weighted by different Jacobians and can reinforce or cancel. Thus the one-dimensional example does not prove vanishing of every primitive gradient or of the full camera-gradient vector.

For Fig.~\ref{fig:real_scene_gradients}, we use a fixed reconstruction of the Mip-NeRF 360 \textit{garden} scene and four reference views: frames 2, 4, 8, and 16 in filename order. Each view is independently perturbed by a camera-local rotation $\delta\phi_y$ about its $y$ axis. We sample $\delta\phi_y=0.002,0.004,\ldots,0.1$ radians. Every measurement restarts from the corresponding reference pose, performs one forward/backward pass, and takes no optimization step. Scene parameters and intrinsics remain fixed. The diagnostic loss $\mathcal L_{\mathrm{rgb}}$ is mean squared RGB error against the observed image, distinct from the refinement objectives in the main text.

We record
\begin{equation}
 \begin{aligned}
 g_x&=\sum_i
 \frac{\partial\mathcal L_{\mathrm{rgb}}}
      {\partial p_{i,x}^{\mathrm{ndc}}},\\
 g_{\mathrm{yaw}}&=
 \frac{\partial\mathcal L_{\mathrm{rgb}}}{\partial\delta\phi_y},
 \end{aligned}
 \label{eq:measured_alignment_gradients}
\end{equation}
where $\mathbf p_i^{\mathrm{ndc}}$ denotes the projected center in normalized device coordinates. Values are signed, unnormalized, and unsmoothed. Fluctuations and sign reversals at larger offsets are retained in the plot.

\section{Propagation of pose uncertainty}
\label{app:pose_projection}

\subsection{Local pose convention}

The pose parameters optimized in the main-text model are
\begin{equation}
 \Psi_{\mathrm{pose}}
 =\left\{\bar{\mathbf T}_k,\boldsymbol\Sigma_{\xi,k}\right\}_{k=1}^{K}.
 \label{eq:camera_parameters}
\end{equation}
For clarity, omit the frame and primitive indices temporarily. Let
\begin{equation}
 \bar{\mathbf T}=
 \begin{bmatrix}\bar{\mathbf R}&\bar{\mathbf t}\\
                 \mathbf0^\top&1\end{bmatrix},
 \qquad
 \bar{\mathbf v}=\bar{\mathbf R}\mathbf x+\bar{\mathbf t}.
\end{equation}
With translation-first perturbations, the Lie-algebra matrix is
\begin{equation}
 \widehat{\delta\boldsymbol\xi}
 =
 \begin{bmatrix}
 [\delta\boldsymbol\phi]_\times&\delta\boldsymbol\rho\\
 \mathbf0^\top&0
 \end{bmatrix},
 \qquad
 \delta\boldsymbol\xi=
 \begin{bmatrix}\delta\boldsymbol\rho\\\delta\boldsymbol\phi\end{bmatrix}.
\end{equation}
Here $[\mathbf a]_\times\mathbf b=\mathbf a\times\mathbf b$. For the left perturbation $\mathbf T=\exp(\widehat{\delta\boldsymbol\xi})\bar{\mathbf T}$,
\begin{equation}
 \exp(\widehat{\delta\boldsymbol\xi})
 =\mathbf I_4+\widehat{\delta\boldsymbol\xi}
   +O(\|\delta\boldsymbol\xi\|^2).
\end{equation}
Applying this expansion to the nominal camera-space point yields
\begin{equation}
 \begin{aligned}
 \mathbf v
 &\approx\bar{\mathbf v}
       +\delta\boldsymbol\rho
       +[\delta\boldsymbol\phi]_\times\bar{\mathbf v}\\
 &=\bar{\mathbf v}+\delta\boldsymbol\rho
       -[\bar{\mathbf v}]_\times\delta\boldsymbol\phi\\
 &=\bar{\mathbf v}
       +\begin{bmatrix}\mathbf I_3&-[\bar{\mathbf v}]_\times\end{bmatrix}
        \delta\boldsymbol\xi.
 \end{aligned}
 \label{eq:app_camera_point_linearization}
\end{equation}
This convention fixes the sign of the rotation Jacobian.

\subsection{Pinhole projection Jacobian}

For $\bar{\mathbf v}=(X,Y,Z)^\top$ with $Z>0$, fixed principal point $(c_x,c_y)$, and zero skew, write
\begin{equation}
 \pi(\mathbf v)=
 \begin{bmatrix}f_x X/Z+c_x\\f_y Y/Z+c_y\end{bmatrix}.
 \label{eq:app_pinhole}
\end{equation}
The derivative at the nominal point is
\begin{equation}
 \mathbf D
 =\left.\frac{\partial\pi}{\partial\mathbf v}\right|_{\bar{\mathbf v}}
 =\begin{bmatrix}
 f_x/Z&0&-f_xX/Z^2\\
 0&f_y/Z&-f_yY/Z^2
 \end{bmatrix}.
 \label{eq:app_pinhole_jacobian}
\end{equation}
Combining Eqs.~\eqref{eq:app_camera_point_linearization} and \eqref{eq:app_pinhole_jacobian} gives
\begin{equation}
 \begin{aligned}
 \mathbf p&\approx\bar{\mathbf p}
                   +\mathbf J_\xi\delta\boldsymbol\xi,\\
 \bar{\mathbf p}&=\pi(\bar{\mathbf v}).
 \end{aligned}
 \label{eq:projection_linearization}
\end{equation}
The pose Jacobian can be written in two blocks:
\begin{equation}
 \begin{aligned}
 \mathbf J_\xi
 &=\mathbf D\begin{bmatrix}\mathbf I_3&-[\bar{\mathbf v}]_\times\end{bmatrix}
   =\begin{bmatrix}\mathbf J_\rho&\mathbf J_\phi\end{bmatrix},\\
 \mathbf J_\rho&=\mathbf D,\qquad
 \mathbf J_\phi=-\mathbf D[\bar{\mathbf v}]_\times.
 \end{aligned}
 \label{eq:projection_jacobians}
\end{equation}
Writing $x_n=X/Z$ and $y_n=Y/Z$, the rotation block is explicitly
\begin{equation}
 \mathbf J_\phi=
 \begin{bmatrix}
 -f_xx_ny_n&f_x(1+x_n^2)&-f_xy_n\\
 -f_y(1+y_n^2)&f_yx_ny_n&f_yx_n
 \end{bmatrix}.
 \label{eq:app_rotation_jacobian}
\end{equation}

\subsection{Projected moments and shared-camera correlations}

Under the affine model, $\delta\boldsymbol\xi\sim\mathcal N(\mathbf0,\boldsymbol\Sigma_\xi)$ implies
\begin{equation}
 \begin{aligned}
 \mathbb E[\mathbf p]
 &=\bar{\mathbf p}+\mathbf J_\xi\mathbb E[\delta\boldsymbol\xi]
 =\bar{\mathbf p},\\
 \operatorname{Cov}(\mathbf p)
 &=\mathbb E[(\mathbf p-\bar{\mathbf p})(\mathbf p-\bar{\mathbf p})^\top]\\
 &=\mathbf J_\xi\mathbb E[\delta\boldsymbol\xi\delta\boldsymbol\xi^\top]
                  \mathbf J_\xi^\top\\
 &=\mathbf J_\xi\boldsymbol\Sigma_\xi\mathbf J_\xi^\top.
 \end{aligned}
 \label{eq:app_pose_moments}
\end{equation}
For two primitives in the same view, the shared perturbation also gives
\begin{equation}
 \begin{aligned}
 \operatorname{Cov}(\mathbf p_i,\mathbf p_j)
 &=\mathbb E[
    \mathbf J_{\xi,i}\delta\boldsymbol\xi
    (\mathbf J_{\xi,j}\delta\boldsymbol\xi)^\top]\\
 &=\mathbf J_{\xi,i}\boldsymbol\Sigma_\xi\mathbf J_{\xi,j}^\top.
 \end{aligned}
 \label{eq:cross_primitive_covariance}
\end{equation}
This generally does not vanish for $i\ne j$. The independent-coverage approximation used for compositing is therefore additional to the projection linearization.

The geometric footprint covariance has a different origin:
\begin{equation}
 \mathbf S_i=
 \mathbf D_i\bar{\mathbf R}\mathbf Q_i\bar{\mathbf R}^{\top}\mathbf D_i^\top
 +\mathbf S_{\mathrm{filter},i}.
 \label{eq:app_geometric_covariance}
\end{equation}
Here $\mathbf S_{\mathrm{filter},i}$ denotes any pixel-filter term included by the baseline renderer. $\mathbf S_i$ describes the spatial extent of a primitive; $\mathbf U_i$ describes displacement of its projected center due to camera uncertainty. ProbProj holds $\mathbf S_i$ at its nominal value during the expectation. The projected Gaussian is exact for the affine model only: nonlinear projection can introduce mean shifts and higher-order effects, particularly near zero depth or under broad pose perturbations.

\section{Marginal coverage}
\label{app:coverage}

\subsection{Writing the Gaussian integral}

Suppress the primitive index and let the image dimension be $n=2$. Assume first that $\mathbf S\succ0$ and $\mathbf U\succ0$. For
$\mathbf p\sim\mathcal N(\bar{\mathbf p},\mathbf U)$, define
$\mathbf r=\mathbf u-\bar{\mathbf p}$ and $\mathbf z=\mathbf p-\bar{\mathbf p}$.
The marginal coverage is
\begin{equation}
 \begin{aligned}
 q(\mathbf u)
 &=\int_{\mathbb R^n}g(\mathbf u,\mathbf p)
       \mathcal N(\mathbf p;\bar{\mathbf p},\mathbf U)\,d\mathbf p\\
 &=\frac{1}{(2\pi)^{n/2}|\mathbf U|^{1/2}}
   \int_{\mathbb R^n}
   \exp\!\left[-\frac12 E(\mathbf z)\right]d\mathbf z,
 \end{aligned}
 \label{eq:app_coverage_integral}
\end{equation}
where $|\cdot|$ denotes determinant and
\begin{equation}
 \begin{aligned}
 E(\mathbf z)
 &=(\mathbf r-\mathbf z)^\top\mathbf S^{-1}(\mathbf r-\mathbf z)
       +\mathbf z^\top\mathbf U^{-1}\mathbf z\\
 &=\mathbf r^\top\mathbf S^{-1}\mathbf r
   -2\mathbf z^\top\mathbf S^{-1}\mathbf r
   +\mathbf z^\top(\mathbf S^{-1}+\mathbf U^{-1})\mathbf z.
 \end{aligned}
 \label{eq:app_coverage_exponent}
\end{equation}

\subsection{Completing the square}

Introduce
\begin{equation}
 \boldsymbol\Lambda=\mathbf S^{-1}+\mathbf U^{-1},\qquad
 \mathbf h=\mathbf S^{-1}\mathbf r,\qquad
 \mathbf m=\boldsymbol\Lambda^{-1}\mathbf h.
\end{equation}
Since $\boldsymbol\Lambda\mathbf m=\mathbf h$,
\begin{equation}
 \begin{aligned}
 \mathbf z^\top\boldsymbol\Lambda\mathbf z-2\mathbf z^\top\mathbf h
 &=(\mathbf z-\mathbf m)^\top\boldsymbol\Lambda(\mathbf z-\mathbf m)
   -\mathbf h^\top\boldsymbol\Lambda^{-1}\mathbf h.
 \end{aligned}
\end{equation}
The integral over the centered Gaussian is
\begin{equation}
 \int_{\mathbb R^n}
 e^{-\frac12(\mathbf z-\mathbf m)^\top
                  \boldsymbol\Lambda(\mathbf z-\mathbf m)}\,d\mathbf z
 =(2\pi)^{n/2}|\boldsymbol\Lambda|^{-1/2}.
\end{equation}
Thus Eq.~\eqref{eq:app_coverage_integral} becomes
\begin{equation}
 \begin{aligned}
 q(\mathbf u)
 &=|\mathbf U|^{-1/2}|\boldsymbol\Lambda|^{-1/2}\\
 &\quad{}\times
 \exp\!\left\{-\frac12\mathbf r^\top
 [\mathbf S^{-1}
  -\mathbf S^{-1}\boldsymbol\Lambda^{-1}\mathbf S^{-1}]
 \mathbf r\right\}.
 \end{aligned}
 \label{eq:app_coverage_completed}
\end{equation}

\subsection{Simplifying the determinant and exponent}

Let $\mathbf B=\mathbf S+\mathbf U$. Matrix order matters, but
\begin{equation}
 \begin{aligned}
 \boldsymbol\Lambda
 &=\mathbf S^{-1}\mathbf B\mathbf U^{-1},\\
 \boldsymbol\Lambda^{-1}
 &=\mathbf U\mathbf B^{-1}\mathbf S,\\
 |\mathbf U|\,|\boldsymbol\Lambda|
 &=|\mathbf B|/|\mathbf S|.
 \end{aligned}
 \label{eq:app_determinant_identity}
\end{equation}
For the exponent,
\begin{equation}
 \begin{aligned}
 \mathbf S^{-1}
 -\mathbf S^{-1}\boldsymbol\Lambda^{-1}\mathbf S^{-1}
 &=\mathbf S^{-1}-\mathbf S^{-1}\mathbf U\mathbf B^{-1}\\
 &=\mathbf S^{-1}(\mathbf I-\mathbf U\mathbf B^{-1})\\
 &=\mathbf S^{-1}(\mathbf B-\mathbf U)\mathbf B^{-1}\\
 &=\mathbf B^{-1}.
 \end{aligned}
 \label{eq:app_inverse_identity}
\end{equation}
Substitution gives the main-text marginal coverage:
\begin{equation}
 q(\mathbf u)
 =\sqrt{\frac{|\mathbf S|}{|\mathbf S+\mathbf U|}}\,
   \exp\!\left[-\frac12
   (\mathbf u-\bar{\mathbf p})^\top
   (\mathbf S+\mathbf U)^{-1}
   (\mathbf u-\bar{\mathbf p})\right].
 \label{eq:app_coverage_closed_form}
\end{equation}

A singular covariance $\mathbf U\succeq0$ is handled by taking
$\mathbf U_\eta=\mathbf U+\eta\mathbf I$, $\eta\downarrow0$. The Gaussian distributions converge to the possibly degenerate center distribution, and the bounded continuous kernel has the limiting expectation in Eq.~\eqref{eq:app_coverage_closed_form}. Since $\mathbf S\succ0$, $\mathbf S+\mathbf U$ remains invertible.

The integrated mass is unchanged:
\begin{equation}
 \begin{aligned}
 \int_{\mathbb R^n}q(\mathbf u)\,d\mathbf u
 &=\sqrt{\frac{|\mathbf S|}{|\mathbf B|}}
   (2\pi)^{n/2}|\mathbf B|^{1/2}\\
 &=(2\pi)^{n/2}|\mathbf S|^{1/2}\\
 &=\int_{\mathbb R^n}g(\mathbf u,\bar{\mathbf p})\,d\mathbf u.
 \end{aligned}
 \label{eq:app_mass_preservation}
\end{equation}
This identity concerns the continuous, unbounded image plane; finite images and renderer truncation can change the captured mass. The determinant factor is required for the identity. Since $0\le g\le1$, its expectation also satisfies $0\le q\le1$.

\subsection{Effect of increasing covariance}
\label{sec:adaptive_scope}
\label{app:adaptive_derivatives}

For fixed $\mathbf S$ and $\mathbf r$, the logarithm of the marginal kernel is
\begin{equation}
 \log q=\frac12\log|\mathbf S|-\frac12\log|\mathbf B|
        -\frac12\mathbf r^\top\mathbf B^{-1}\mathbf r.
\end{equation}
Using the differential identities
\begin{equation}
 \begin{aligned}
 d\log|\mathbf B|&=\operatorname{tr}(\mathbf B^{-1}d\mathbf B),\\
 d\mathbf B^{-1}&=-\mathbf B^{-1}(d\mathbf B)\mathbf B^{-1},
 \end{aligned}
\end{equation}
we obtain
\begin{equation}
 d\log q=\frac12\operatorname{tr}
 \left[
 \left(\mathbf B^{-1}\mathbf r\mathbf r^\top\mathbf B^{-1}
       -\mathbf B^{-1}\right)d\mathbf U
 \right],
 \label{eq:app_kernel_differential}
\end{equation}
where $d\mathbf B=d\mathbf U$. For $\mathbf U(t)=\mathbf U+t\mathbf w\mathbf w^\top$,
\begin{equation}
 \left.\frac{d\log q}{dt}\right|_{t=0}
 =\frac12\left[
   (\mathbf w^\top\mathbf B^{-1}\mathbf r)^2
   -\mathbf w^\top\mathbf B^{-1}\mathbf w\right].
 \label{eq:kernel_covariance_derivative}
\end{equation}
For nonzero $\mathbf w$, this derivative is negative at $\mathbf r=\mathbf0$. Away from the center, it is positive when the squared first term exceeds the second. Coverage can therefore increase in displaced regions while decreasing near the peak.

For completeness, at fixed $\mathbf U$ and $\mathbf S$,
\begin{equation}
 \nabla_{\bar{\mathbf p}}q=q\,\mathbf B^{-1}\mathbf r.
 \label{eq:app_center_kernel_gradient}
\end{equation}
If $\mathbf U=\mathbf J_\xi\boldsymbol\Sigma_\xi\mathbf J_\xi^\top$ with $\mathbf J_\xi$ held fixed for this partial derivative, then
\begin{equation}
 \begin{aligned}
 \nabla_{\boldsymbol\Sigma_\xi}\log q
 &=\mathbf J_\xi^\top\mathbf G\mathbf J_\xi,\\
 \mathbf G&=\frac12\left(
 \mathbf B^{-1}\mathbf r\mathbf r^\top\mathbf B^{-1}
 -\mathbf B^{-1}\right).
 \end{aligned}
 \label{eq:app_covariance_parameter_gradient}
\end{equation}
These are kernel derivatives, not a guarantee that increasing covariance reduces the image loss or escapes every poor initialization. The full objective aggregates residuals, compositing, and all continuous parameter dependencies. In particular, gradients with respect to camera means also include changes in the Jacobians and nominal footprints.

\section{Compositing and optimization objectives}
\label{app:compositing}

\subsection{The independent marginal approximation}

The shared random camera couples projected centers through Eq.~\eqref{eq:cross_primitive_covariance}. Even if coverage events are independent conditional on that camera, marginalizing it generally introduces dependence. Under conditional independence, for $i\ne j$ the law of total covariance gives
\begin{equation}
 \begin{aligned}
 \operatorname{Cov}(V_i,V_j)
 &=\mathbb E_{\mathbf T}[
     \operatorname{Cov}(V_i,V_j\mid\mathbf T)]\\
 &\quad+\operatorname{Cov}_{\mathbf T}
       (\mathbb E[V_i\mid\mathbf T],\mathbb E[V_j\mid\mathbf T])\\
 &=\operatorname{Cov}_{\mathbf T}(g_i(\mathbf T),g_j(\mathbf T)).
 \end{aligned}
 \label{eq:app_coverage_dependence}
\end{equation}
To obtain efficient moments, ProbProj approximates the pixelwise joint law by
\begin{equation}
 p(V_1,\ldots,V_N)
 \approx\prod_{i=1}^{N}\operatorname{Bernoulli}(V_i;q_i).
 \label{eq:coverage_factorization}
\end{equation}
All derivations below are exact under this factorized model. They approximate the moments of the model with a shared random camera.

\subsection{Moments of the blending coefficient}

Opacity $o_i$ is deterministic, and the random coefficient is $\alpha_i=o_iV_i$. Since $V_i^2=V_i$,
\begin{equation}
 \begin{aligned}
 a_i:=\mathbb E[\alpha_i]&=o_i\mathbb E[V_i]=o_iq_i,\\
 b_i:=\mathbb E[\alpha_i^2]&=o_i^2\mathbb E[V_i^2]=o_i^2q_i,\\
 \operatorname{Var}(\alpha_i)&=b_i-a_i^2=o_i^2q_i(1-q_i),\\
 \mathbb E[(1-\alpha_i)^2]&=1-2a_i+b_i.
 \end{aligned}
 \label{eq:app_alpha_moments}
\end{equation}
The second moment $b_i$ is not $a_i^2$. This distinction is needed for the rendered variance.

\subsection{Mean recurrence and front-to-back form}

Index primitives from near to far as $i=1,\ldots,N$, and composite from back to front:
\begin{equation}
 \begin{aligned}
 \mathbf Y_{N+1}&=\mathbf c_{\mathrm{bg}},\\
 \mathbf Y_i&=\alpha_i\mathbf c_i+(1-\alpha_i)\mathbf Y_{i+1}.
 \end{aligned}
 \label{eq:app_random_compositing}
\end{equation}
For channel $\ell$, let $\mu_{i,\ell}=\mathbb E[Y_{i,\ell}]$. Independence of $\alpha_i$ and $Y_{i+1,\ell}$ gives
\begin{equation}
 \begin{aligned}
 \mu_{i,\ell}
 &=\mathbb E[\alpha_i]c_{i,\ell}
   +\mathbb E[1-\alpha_i]\,\mathbb E[Y_{i+1,\ell}]\\
 &=a_ic_{i,\ell}+(1-a_i)\mu_{i+1,\ell}.
 \end{aligned}
 \label{eq:app_mean_recurrence}
\end{equation}
Expanding the first two layers illustrates the accumulated transmittance:
\begin{equation}
 \begin{aligned}
 \boldsymbol\mu_1
 &=a_1\mathbf c_1+(1-a_1)\boldsymbol\mu_2\\
 &=a_1\mathbf c_1+(1-a_1)a_2\mathbf c_2\\
 &\quad+(1-a_1)(1-a_2)\boldsymbol\mu_3.
 \end{aligned}
\end{equation}
Continuing to the background yields the front-to-back form of the main-text mean recurrence:
\begin{equation}
 \begin{aligned}
 \boldsymbol\mu&=\sum_{i=1}^{N}\tau_i a_i\mathbf c_i
      +\tau_{N+1}\mathbf c_{\mathrm{bg}},\\
 \tau_i&=\prod_{j<i}(1-a_j),\qquad\tau_1=1.
 \end{aligned}
 \label{eq:front_to_back_mean}
\end{equation}
Thus replacing the deterministic footprint by $q_i$ produces the mean of the factorized coverage model.

\subsection{Variance recurrence by total variance}

Let $v_{i,\ell}=\operatorname{Var}(Y_{i,\ell})$. Conditioning on $\alpha_i$,
\begin{equation}
 \begin{aligned}
 \mathbb E[Y_{i,\ell}\mid\alpha_i]
 &=\alpha_ic_{i,\ell}+(1-\alpha_i)\mu_{i+1,\ell}\\
 &=\mu_{i+1,\ell}+\alpha_i(c_{i,\ell}-\mu_{i+1,\ell}),\\
 \operatorname{Var}(Y_{i,\ell}\mid\alpha_i)
 &=(1-\alpha_i)^2v_{i+1,\ell}.
 \end{aligned}
\end{equation}
The law of total variance separates the two contributions:
\begin{equation}
 \begin{aligned}
 v_{i,\ell}
 &=\mathbb E[\operatorname{Var}(Y_{i,\ell}\mid\alpha_i)]\\
 &\quad+\operatorname{Var}(\mathbb E[Y_{i,\ell}\mid\alpha_i]).
 \end{aligned}
 \label{eq:app_total_variance}
\end{equation}
Using Eq.~\eqref{eq:alpha_moments},
\begin{equation}
 \begin{aligned}
 \mathbb E[\operatorname{Var}(Y_{i,\ell}\mid\alpha_i)]
 &=(1-2a_i+b_i)v_{i+1,\ell},\\
 \operatorname{Var}(\mathbb E[Y_{i,\ell}\mid\alpha_i])
 &=(b_i-a_i^2)(c_{i,\ell}-\mu_{i+1,\ell})^2.
 \end{aligned}
\end{equation}
Therefore
\begin{equation}
 \begin{aligned}
 \mu_{i,\ell}&=a_ic_{i,\ell}+(1-a_i)\mu_{i+1,\ell},\\
 v_{i,\ell}&=(1-2a_i+b_i)v_{i+1,\ell}\\
 &\quad+(b_i-a_i^2)(c_{i,\ell}-\mu_{i+1,\ell})^2,
 \end{aligned}
 \label{eq:moment_recurrences}
\end{equation}
initialized with $\mu_{N+1,\ell}=c_{\mathrm{bg},\ell}$ and $v_{N+1,\ell}=0$.

The raw-second-moment recurrence in main-text Eq.~\eqref{eq:color_moments} follows by squaring the compositing equation. Let $m^{(2)}_{i,\ell}=\mathbb E[Y_{i,\ell}^2]$. Then
\begin{equation}
 \begin{aligned}
 Y_{i,\ell}^2
 &=\alpha_i^2c_{i,\ell}^2
   +2\alpha_i(1-\alpha_i)c_{i,\ell}Y_{i+1,\ell}\\
 &\quad+(1-\alpha_i)^2Y_{i+1,\ell}^2,\\
 m^{(2)}_{i,\ell}
 &=b_ic_{i,\ell}^2
   +2(a_i-b_i)c_{i,\ell}\mu_{i+1,\ell}\\
 &\quad+(1-2a_i+b_i)m^{(2)}_{i+1,\ell}.
 \end{aligned}
 \label{eq:app_raw_second_moment}
\end{equation}
Subtracting $\mu_{i,\ell}^2$ and substituting
$m^{(2)}_{i+1,\ell}=v_{i+1,\ell}+\mu_{i+1,\ell}^2$
recovers Eq.~\eqref{eq:moment_recurrences}.

\subsection{Likelihood and reconstruction objectives}
\label{app:objectives}

The composited color is generally not Gaussian. A moment-based observation approximation uses
\begin{equation}
 \begin{aligned}
 I_{k,\ell}^\star(\mathbf u)
 &\sim\mathcal N\!\left(\mu_{k,\ell}(\mathbf u),
                        \widetilde v_{k,\ell}(\mathbf u)\right),\\
 \widetilde v_{k,\ell}(\mathbf u)&=v_{k,\ell}(\mathbf u)+\epsilon,
 \qquad \epsilon>0.
 \end{aligned}
 \label{eq:observation_model}
\end{equation}
Factorizing this approximate likelihood over views, pixels, and channels, and abbreviating one observation as $y$, gives
\begin{equation}
 \begin{aligned}
 p(y\mid\mu,\widetilde v)
 &=\frac{1}{\sqrt{2\pi\widetilde v}}
   \exp\!\left[-\frac{(y-\mu)^2}{2\widetilde v}\right],\\
 -\log p(y\mid\mu,\widetilde v)
 &=\frac12\left[
    \log(2\pi)+\log\widetilde v+\frac{(y-\mu)^2}{\widetilde v}\right].
 \end{aligned}
\end{equation}
Summing and dropping the constant $\frac12\log(2\pi)$ gives
Eq.~\eqref{eq:camera_nll}, without additional variance weights or regularizers. Cross-channel and cross-pixel dependencies are not represented by this factorized Gaussian likelihood.

For one observation with loss $\ell$, its partial derivatives are
\begin{equation}
 \begin{aligned}
 \frac{\partial\ell}{\partial\mu}
 &=\frac{\mu-y}{\widetilde v},\\
 \frac{\partial\ell}{\partial v}
 &=\frac12\left[\frac{1}{\widetilde v}
              -\frac{(y-\mu)^2}{\widetilde v^2}\right].
 \end{aligned}
\end{equation}
For any continuous parameter $\theta$,
\begin{equation}
 \frac{\partial\mathcal L_{\mathrm{NLL}}}{\partial\theta}
 =\sum_{k,\mathbf u,\ell}
 \left[
 \frac{\partial\ell}{\partial\mu}
       \frac{\partial\mu}{\partial\theta}
 +\frac{\partial\ell}{\partial v}
       \frac{\partial v}{\partial\theta}
 \right].
 \label{eq:app_nll_gradient}
\end{equation}
Both paths are differentiated; no additional detachment is applied.

The L1+SSIM objective in Eq.~\eqref{eq:joint_objective} instead supervises the mean image directly. Camera covariance still affects $\boldsymbol\mu$ through $q_i$, so learning it does not require computing $v$. 

The two objectives therefore remain distinct choices within the same projection model.

\section{Continuous-Footprint Alternative}
\label{app:continuous_coverage}

Bernoulli coverage is not required for analytic moment computation.
Under the same affine-center and fixed-footprint assumptions,
we can instead define a continuous blending coefficient:
\begin{equation}
    \alpha_i=o_i g_i(\mathbf u,\mathbf p_i),
    \qquad
    \mathbf p_i\sim
    \mathcal N(\bar{\mathbf p}_i,\mathbf U_i).
    \label{eq:continuous_alpha}
\end{equation}
Here, the footprint $g_i$ and its geometric covariance
$\mathbf S_i$ follow Eq.~\eqref{eq:conditional_coverage}.
Randomness arises solely from the projected center, without
an additional Bernoulli coverage variable.
We retain the independent-marginal approximation across primitives
used in the main text.

\paragraph{Unchanged first moment.}
Writing $\mathbf r_i=\mathbf u-\bar{\mathbf p}_i$,
the expected blending coefficient remains
\begin{equation}
    a_i=\mathbb E[\alpha_i]=o_i q_i,
\end{equation}
where $q_i=\mathbb E[g_i]$ is given by
Eq.~\eqref{eq:marginal_coverage}.
Consequently, under the same factorization,
the rendered mean and any objective depending only on that mean,
including L1+SSIM, are unchanged.

\paragraph{Modified second moment.}
Unlike Bernoulli coverage, the continuous footprint does not satisfy
$g_i^2=g_i$.
Its square is another Gaussian kernel:
\begin{equation}
    g_i(\mathbf u,\mathbf p_i)^2
    =
    \exp\!\left[
    -\frac12(\mathbf u-\mathbf p_i)^\top
    (\mathbf S_i/2)^{-1}
    (\mathbf u-\mathbf p_i)
    \right].
\end{equation}
Applying the same Gaussian product integral gives
\begin{equation}
    \begin{aligned}
        h_i
        &:=\mathbb E[g_i^2]\\
        &=\sqrt{
        \frac{\det\mathbf S_i}
             {\det(\mathbf S_i+2\mathbf U_i)}
        }\,
        \exp\!\left[
        -\mathbf r_i^\top
        (\mathbf S_i+2\mathbf U_i)^{-1}
        \mathbf r_i
        \right].
    \end{aligned}
    \label{eq:continuous_second_kernel}
\end{equation}
The second moment therefore becomes
\begin{equation}
    b_i^{\mathrm{cont}}=o_i^2h_i,
    \qquad
    b_i^{\mathrm{Bern}}=o_i^2q_i.
    \label{eq:second_moment_comparison}
\end{equation}
The compositing recurrences in
Eq.~\eqref{eq:moment_recurrences} remain valid:
they require independence and the first two alpha moments,
rather than a particular alpha distribution.
Only the expression for $b_i$ changes.

\paragraph{Computational comparison.}
Table~\ref{tab:coverage_moment_cost} summarizes the differences
when both rendering mean and variance are required.
In the continuous model, the inverse and determinant of
$\mathbf S_i+2\mathbf U_i$ can be precomputed once per primitive
per view.
However, $h_i$ must still be evaluated at each participating pixel.
\textbf{Each primitive--pixel interaction therefore requires
one additional Gaussian-kernel evaluation involving
$\mathbf S_i+2\mathbf U_i$, together with its corresponding
backward computation.}
The Bernoulli model reuses $q_i$ for both moments and avoids
this additional kernel computation.

These additional costs apply when computing the rendered variance
and its gradients, as required by the NLL objective.
For mean-only rendering with L1+SSIM,
the two formulations require the same computation.

\begin{table}[t]
    \centering
    \caption{
    Comparison of coverage models when computing both first
    and second moments.
    Kernel counts refer to each primitive--pixel interaction;
    the compositing recurrences are identical.
    }
    \label{tab:coverage_moment_cost}
    \small
    \setlength{\tabcolsep}{4pt}
    \renewcommand{\arraystretch}{1.15}
    \begin{tabular}{@{}lcc@{}}
        \hline
        Quantity & Bernoulli & Continuous \\
        \hline
        First moment $a_i$
            & $o_iq_i$ & $o_iq_i$ \\
        Second moment $b_i$
            & $o_i^2q_i$ & $o_i^2h_i$ \\
        Gaussian kernels
            & $q_i$ & $q_i,\ h_i$ \\
        Kernel evaluations
            & $1$ & $2$ \\
        Kernel backward paths
            & Through $q_i$ & Through $q_i,\ h_i$ \\
        \hline
    \end{tabular}
\end{table}

\section{Intrinsic uncertainty: focal length}
\label{app:intrinsics}

\subsection{Joint intrinsic and extrinsic perturbations}

The main text develops pose uncertainty with intrinsics fixed during the derivation. The same first-order propagation applies to an intrinsic parameter vector $\boldsymbol\kappa$. Write
\begin{equation}
 \boldsymbol\kappa=\bar{\boldsymbol\kappa}+\delta\boldsymbol\kappa,
 \qquad
 \delta\mathbf z=
 \begin{bmatrix}\delta\boldsymbol\xi\\\delta\boldsymbol\kappa\end{bmatrix},
 \qquad
 \delta\mathbf z\sim\mathcal N(\mathbf0,\boldsymbol\Sigma_z).
\end{equation}
Allowing a cross-covariance block gives
\begin{equation}
 \boldsymbol\Sigma_z=
 \begin{bmatrix}
 \boldsymbol\Sigma_\xi&\mathbf C_{\xi\kappa}\\
 \mathbf C_{\xi\kappa}^\top&\boldsymbol\Sigma_\kappa
 \end{bmatrix},
 \qquad
 \mathbf C_{\xi\kappa}
 =\mathbb E[\delta\boldsymbol\xi\,\delta\boldsymbol\kappa^\top].
 \label{eq:app_joint_camera_covariance}
\end{equation}
The projection expansion at the nominal camera is
\begin{equation}
 \begin{aligned}
 \mathbf p&\approx\bar{\mathbf p}
   +\mathbf J_\xi\delta\boldsymbol\xi
   +\mathbf J_\kappa\delta\boldsymbol\kappa,\\
 \mathbf J_\kappa
 &=\left.\frac{\partial\pi(\mathbf v,\boldsymbol\kappa)}
                {\partial\boldsymbol\kappa}\right|_
                {(\bar{\mathbf v},\bar{\boldsymbol\kappa})}.
 \end{aligned}
 \label{eq:app_joint_projection}
\end{equation}
Multiplying the covariance blocks explicitly,
\begin{equation}
 \begin{aligned}
 \mathbf U
 &=\begin{bmatrix}\mathbf J_\xi&\mathbf J_\kappa\end{bmatrix}
   \boldsymbol\Sigma_z
   \begin{bmatrix}\mathbf J_\xi^\top\\\mathbf J_\kappa^\top\end{bmatrix}\\
 &=\mathbf J_\xi\boldsymbol\Sigma_\xi\mathbf J_\xi^\top
   +\mathbf J_\kappa\boldsymbol\Sigma_\kappa\mathbf J_\kappa^\top\\
 &\quad+\mathbf J_\xi\mathbf C_{\xi\kappa}\mathbf J_\kappa^\top
   +\mathbf J_\kappa\mathbf C_{\xi\kappa}^\top\mathbf J_\xi^\top.
 \end{aligned}
 \label{eq:app_joint_projected_covariance}
\end{equation}
Independent perturbations imply $\mathbf C_{\xi\kappa}=\mathbf0$, reducing this to
\begin{equation}
 \mathbf U
 =\mathbf J_\xi\boldsymbol\Sigma_\xi\mathbf J_\xi^\top
  +\mathbf J_\kappa\boldsymbol\Sigma_\kappa\mathbf J_\kappa^\top.
 \label{eq:app_independent_intrinsics}
\end{equation}

\subsection{Separate horizontal and vertical focal lengths}

For $\mathbf f=(f_x,f_y)^\top$, with principal point and other intrinsics held fixed, define
\begin{equation}
 \mathbf f=\bar{\mathbf f}+\delta\mathbf f,\qquad
 \delta\mathbf f\sim\mathcal N(\mathbf0,\boldsymbol\Sigma_f).
 \label{eq:app_focal_distribution}
\end{equation}
At $\bar{\mathbf v}=(X,Y,Z)^\top$, let $x_n=X/Z$ and $y_n=Y/Z$. Pinhole projection reads
\begin{equation}
 \begin{aligned}
 p_x&=f_xx_n+c_x,\qquad p_y=f_yy_n+c_y,\\
 \mathbf J_f
 &=\begin{bmatrix}
 \partial p_x/\partial f_x&\partial p_x/\partial f_y\\
 \partial p_y/\partial f_x&\partial p_y/\partial f_y
 \end{bmatrix}
 =\begin{bmatrix}x_n&0\\0&y_n\end{bmatrix}.
 \end{aligned}
 \label{eq:app_focal_jacobian}
\end{equation}
Writing
\begin{equation}
 \boldsymbol\Sigma_f=
 \begin{bmatrix}\sigma_x^2&c_{xy}\\c_{xy}&\sigma_y^2\end{bmatrix},
\end{equation}
the focal contribution is
\begin{equation}
 \begin{aligned}
 \mathbf U_f
 &=\mathbf J_f\boldsymbol\Sigma_f\mathbf J_f^\top\\
 &=\begin{bmatrix}
 x_n^2\sigma_x^2&x_ny_nc_{xy}\\
 x_ny_nc_{xy}&y_n^2\sigma_y^2
 \end{bmatrix}.
 \end{aligned}
 \label{eq:app_focal_covariance}
\end{equation}
For a shared focal covariance $\boldsymbol\Sigma_f$, the induced screen-space covariance $\mathbf U_{f,i}$ depends on the normalized image coordinates $(x_{n,i}, y_{n,i})$ of each primitive.

\subsection{A single shared focal parameter}

For $f_x=f_y=f$ and $\delta f\sim\mathcal N(0,\sigma_f^2)$,
\begin{equation}
 \mathbf j_f=\frac{\partial\mathbf p}{\partial f}
 =\begin{bmatrix}x_n\\y_n\end{bmatrix},
 \qquad
 \delta\mathbf p_f=\mathbf j_f\delta f.
\end{equation}
The induced covariance is rank at most one:
\begin{equation}
 \mathbf U_f
 =\sigma_f^2\mathbf j_f\mathbf j_f^\top
 =\sigma_f^2
 \begin{bmatrix}x_n^2&x_ny_n\\x_ny_n&y_n^2\end{bmatrix}.
 \label{eq:app_scalar_focal_covariance}
\end{equation}
Since
$\bar{\mathbf p}-(c_x,c_y)^\top
=\bar f(x_n,y_n)^\top$,
this contribution lies along the radial direction from the principal point. More generally, for a scalar focal parameter with fixed aspect ratio $f_x=a_xf$, $f_y=a_yf$, replace $\mathbf j_f$ by $(a_xx_n,a_yy_n)^\top$.

\subsection{Combining the extension with probabilistic splatting}

Under independent pose and focal perturbations, for primitive $i$ in view $k$,
\begin{equation}
 \begin{aligned}
 \mathbf U_{k,i}
 &=\mathbf J_{\xi,k,i}\boldsymbol\Sigma_{\xi,k}\mathbf J_{\xi,k,i}^\top\\
 &\quad+\mathbf J_{f,k,i}\boldsymbol\Sigma_f\mathbf J_{f,k,i}^\top,\\
 \mathbf B_{k,i}&=\mathbf S_{k,i}+\mathbf U_{k,i}.
 \end{aligned}
 \label{eq:app_pose_focal_sum}
\end{equation}
The same marginal coverage in Eq.~\eqref{eq:marginal_coverage} and the same compositing equations then apply. No separate rendering derivation is needed.

For shared intrinsics, the focal mean and covariance are shared across frames, while pose means and covariances remain frame-specific:
\begin{equation}
 \Psi_{\mathrm{extended}}
 =\Psi_{\mathrm{pose}}\cup
 \{\bar{\mathbf f},\boldsymbol\Sigma_f\}.
\end{equation}

The derivation freezes the nominal footprint $\mathbf S_i$ during marginalization, so it neglects the effect of focal perturbations on footprint shape and size. The joint first-order expansion also neglects mixed pose--focal terms and higher-order mean shifts. Its local interpretation requires valid nominal focal lengths, and perturbations sufficiently concentrated around that camera.

\section{Connection to camera motion blur}
\label{app:motion_blur}

For a static scene, global shutter, and linear radiometric response, let
$\mathcal R(\Theta,\mathbf T)(\mathbf u)$ denote an instantaneous sharp rendering, with intrinsics held fixed during exposure. An exposure trajectory $\mathbf T_k(t)$ and normalized nonnegative weights satisfy
\begin{equation}
 w_k(t)\ge0,\qquad \int_{t_0}^{t_1}w_k(t)\,dt=1.
\end{equation}
The observed image is the weighted temporal integral~\cite{zhao2024badgaussians}:
\begin{equation}
 I_k^{\mathrm{blur}}(\mathbf u)
 =\int_{t_0}^{t_1}w_k(t)\,
   \mathcal R(\Theta,\mathbf T_k(t))(\mathbf u)\,dt.
 \label{eq:app_temporal_rendering}
\end{equation}
Define the induced pose distribution as the pushforward of exposure time. For any measurable pose set $\mathcal A$,
\begin{equation}
 P_k^{\mathrm{exp}}(\mathcal A)
 =\int_{t_0}^{t_1}
   \mathbf1\{\mathbf T_k(t)\in\mathcal A\}w_k(t)\,dt.
\end{equation}
By the definition of a pushforward distribution, for any integrable function $h$,
\begin{equation}
 \mathbb E_{\mathbf T\sim P_k^{\mathrm{exp}}}[h(\mathbf T)]
 =\int_{t_0}^{t_1}h(\mathbf T_k(t))w_k(t)\,dt.
\end{equation}
Choosing $h(\mathbf T)=\mathcal R(\Theta,\mathbf T)(\mathbf u)$ yields
\begin{equation}
 I_k^{\mathrm{blur}}(\mathbf u)
 =\mathbb E_{\mathbf T\sim P_k^{\mathrm{exp}}}
   [\mathcal R(\Theta,\mathbf T)(\mathbf u)].
 \label{eq:exposure_expectation}
\end{equation}
This identity does not require a physically random trajectory. The exposure distribution can be non-Gaussian and supported on a curve in pose space. ProbProj approximates this distributional view using a local Gaussian pose model, fixed nominal rendering attributes, and factorized coverage; its mean is not an exact evaluation of the general exposure integral. Learned covariances need not equal physical exposure covariances or calibrated posterior uncertainty. The connection explains compatibility with blurred observations without claiming explicit recovery of an exposure trajectory.

\section{Comparison with Monte Carlo rendering.}

\begin{figure*}[t]
    \centering
    \includegraphics[width=0.9\textwidth]{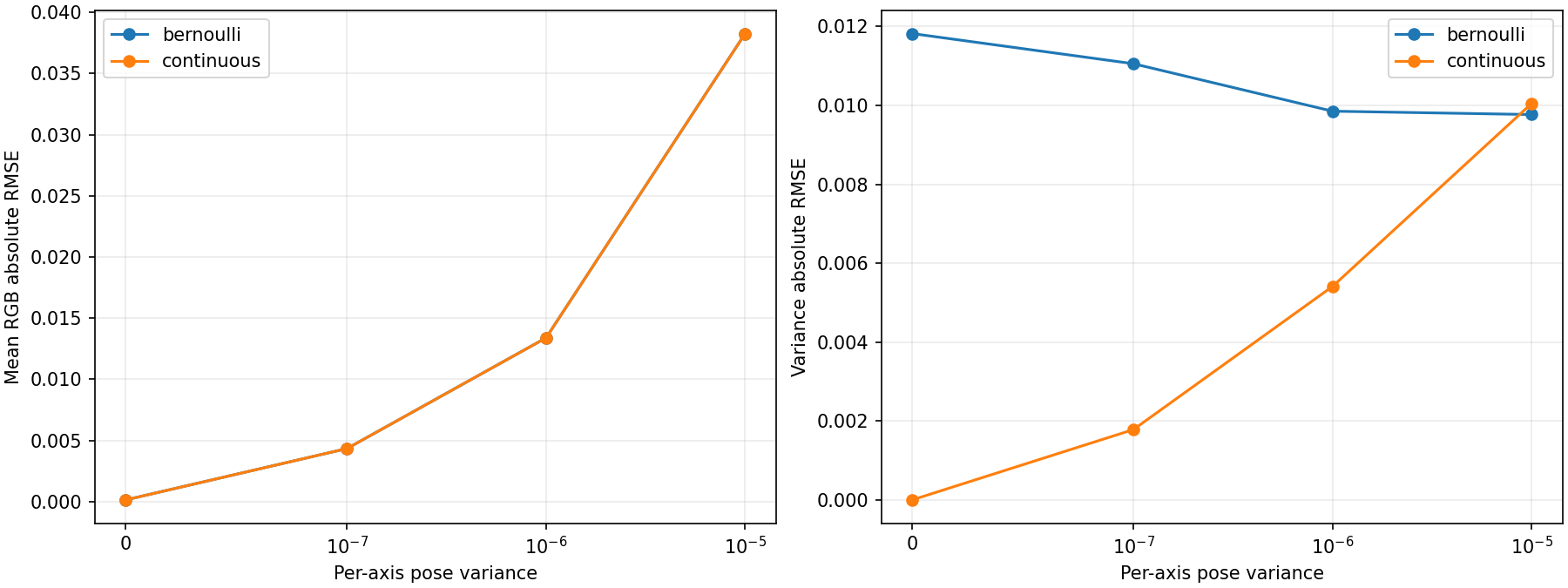}
    \caption{\textbf{Comparison with Monte Carlo rendering on \textit{garden}.}
    We compare the Bernoulli and continuous-footprint formulations on the
    first 20 views, using 2,048 Monte Carlo pose samples per view at each
    per-axis pose variance.
    \textbf{Left:} Both formulations predict the same mean RGB image,
    so their RMSE curves overlap.
    \textbf{Right:} The continuous-footprint variance closely matches the
    Monte Carlo variance at low pose uncertainty. }
    \label{fig:mc_moments}
\end{figure*}

\begin{figure*}[t]
    \centering
    \begin{tabular}{@{}c@{\hspace{0.01\textwidth}}c@{\hspace{0.01\textwidth}}c@{}}
        \textbf{Bernoulli} &
        \textbf{Continuous} &
        \textbf{Monte Carlo} \\[2pt]
        \includegraphics[width=0.32\textwidth]{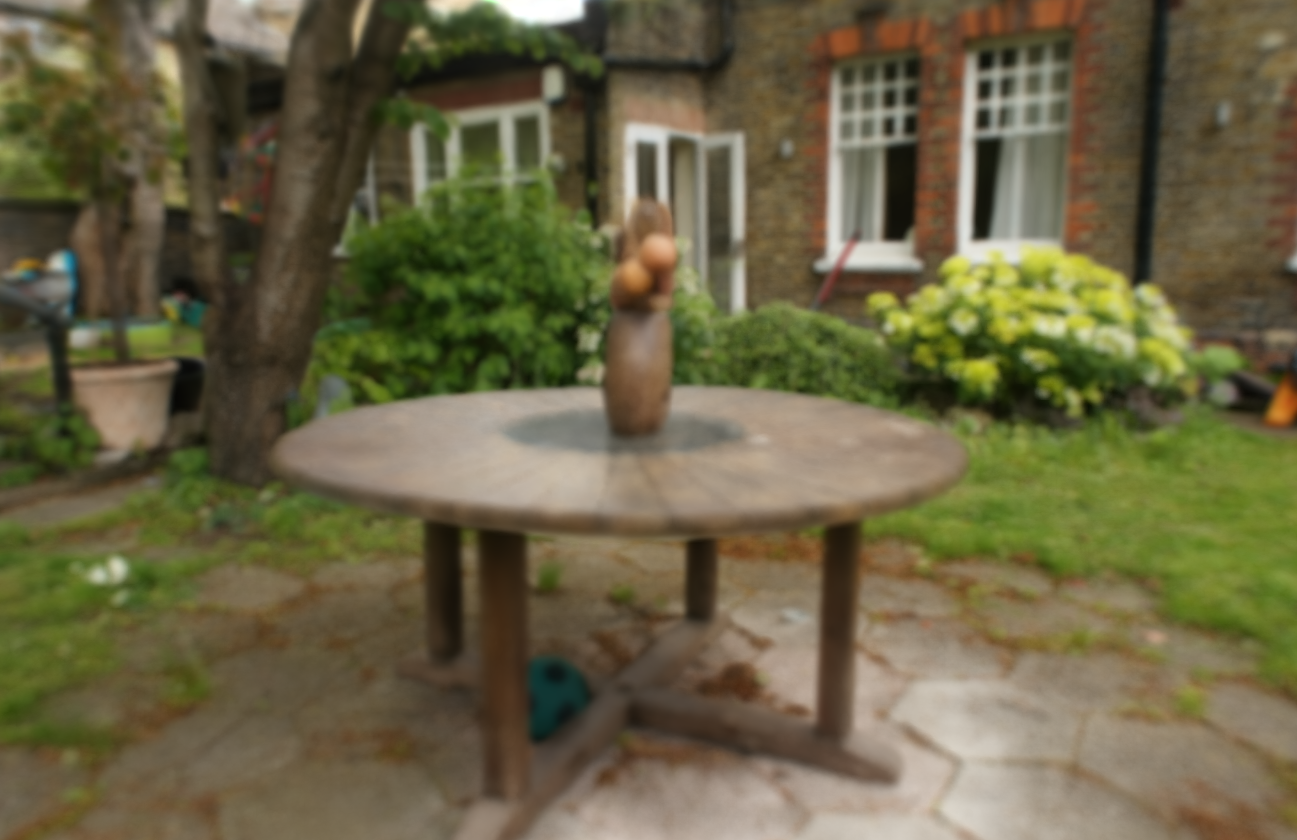} &
        \includegraphics[width=0.32\textwidth]{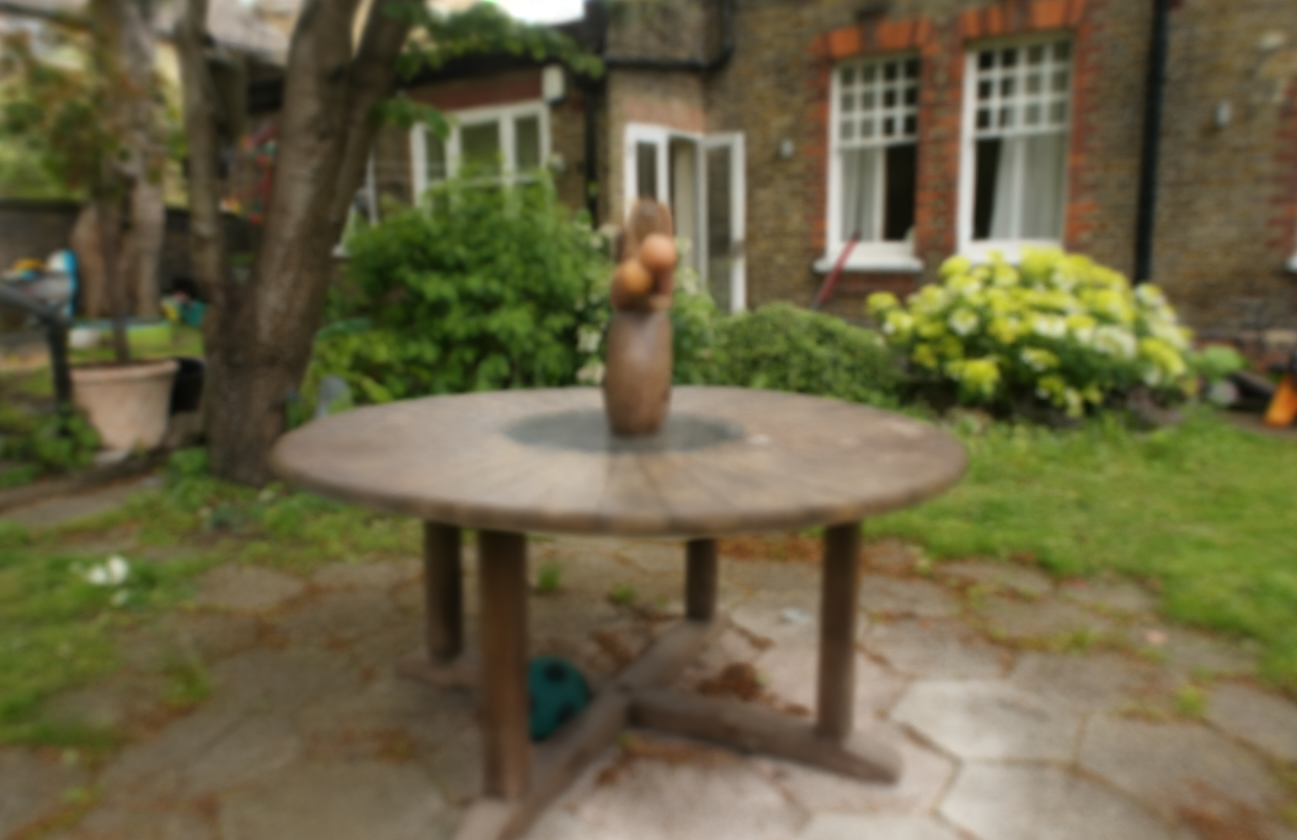} &
        \includegraphics[width=0.32\textwidth]{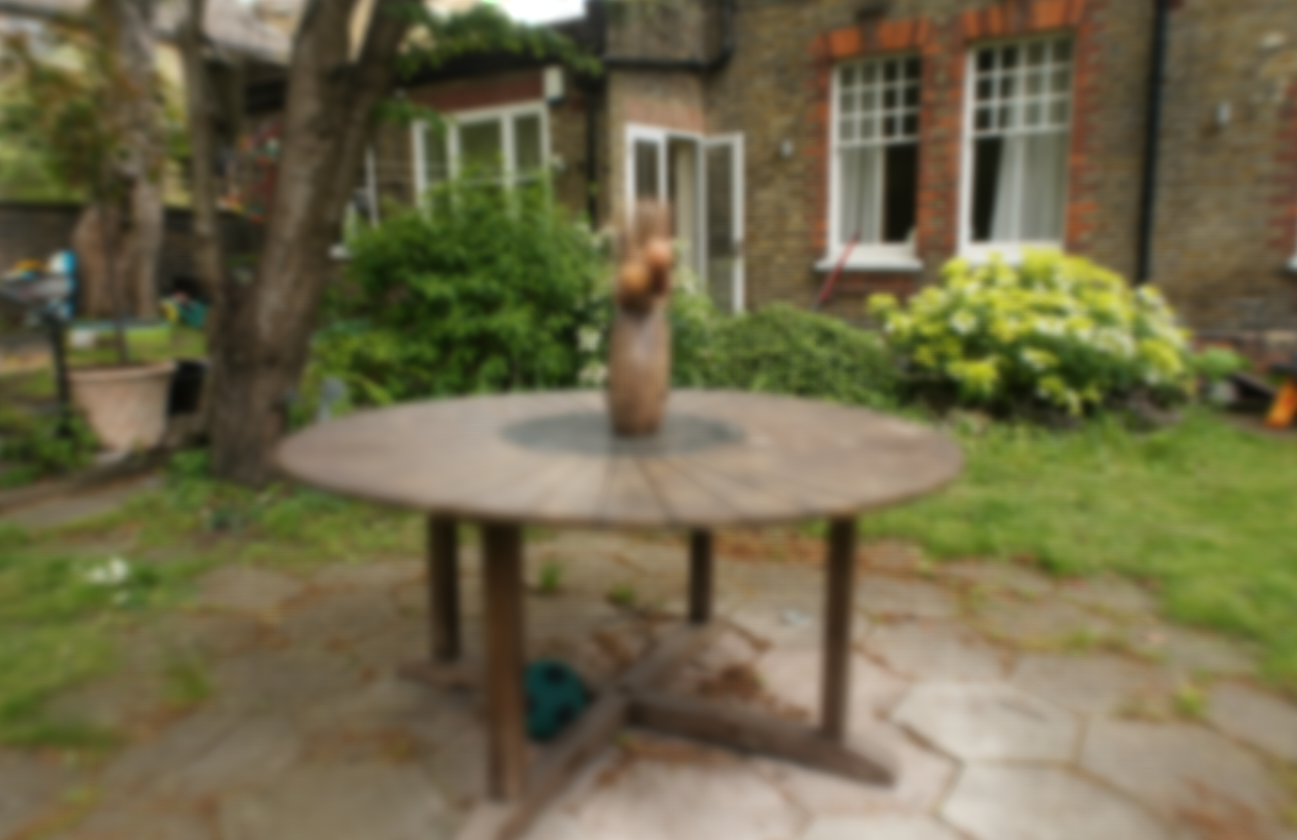} \\[2pt]
        \includegraphics[width=0.32\textwidth]{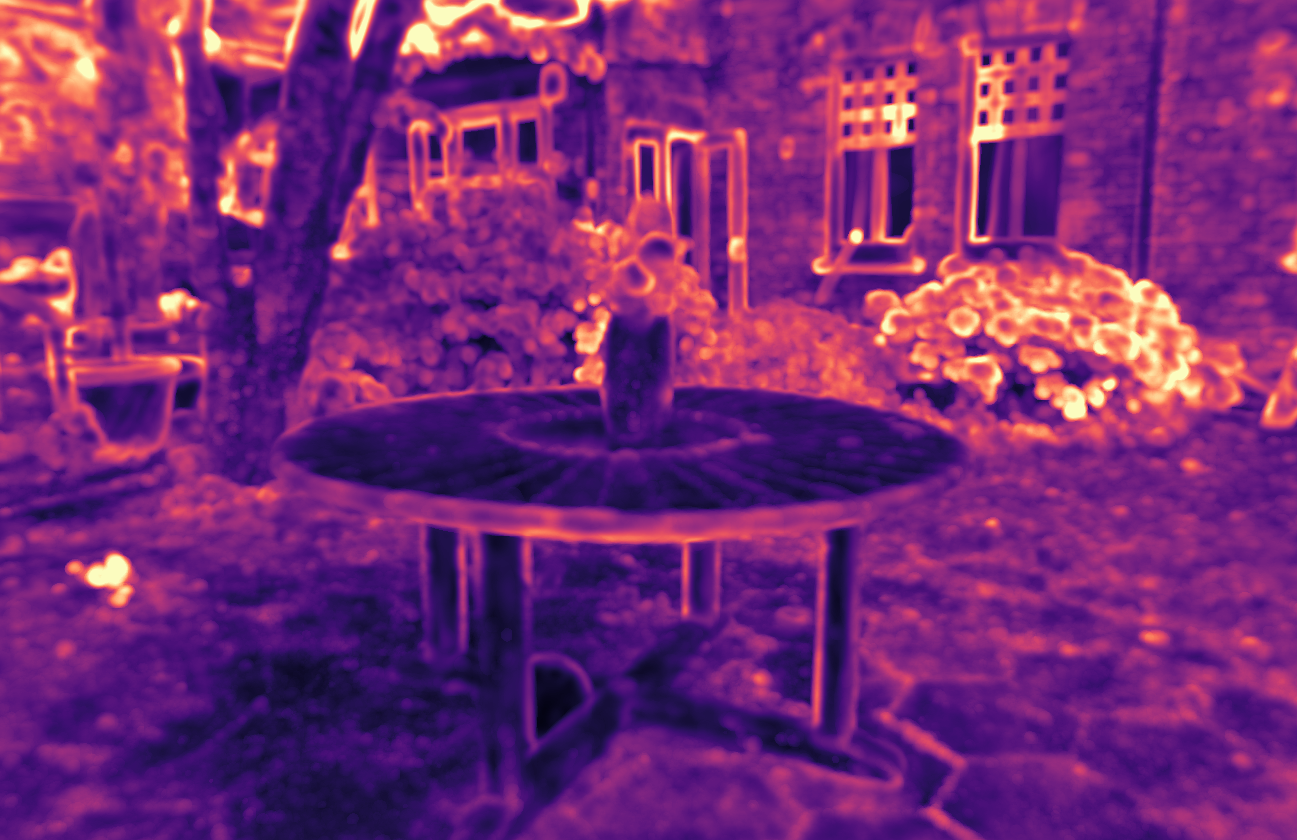} &
        \includegraphics[width=0.32\textwidth]{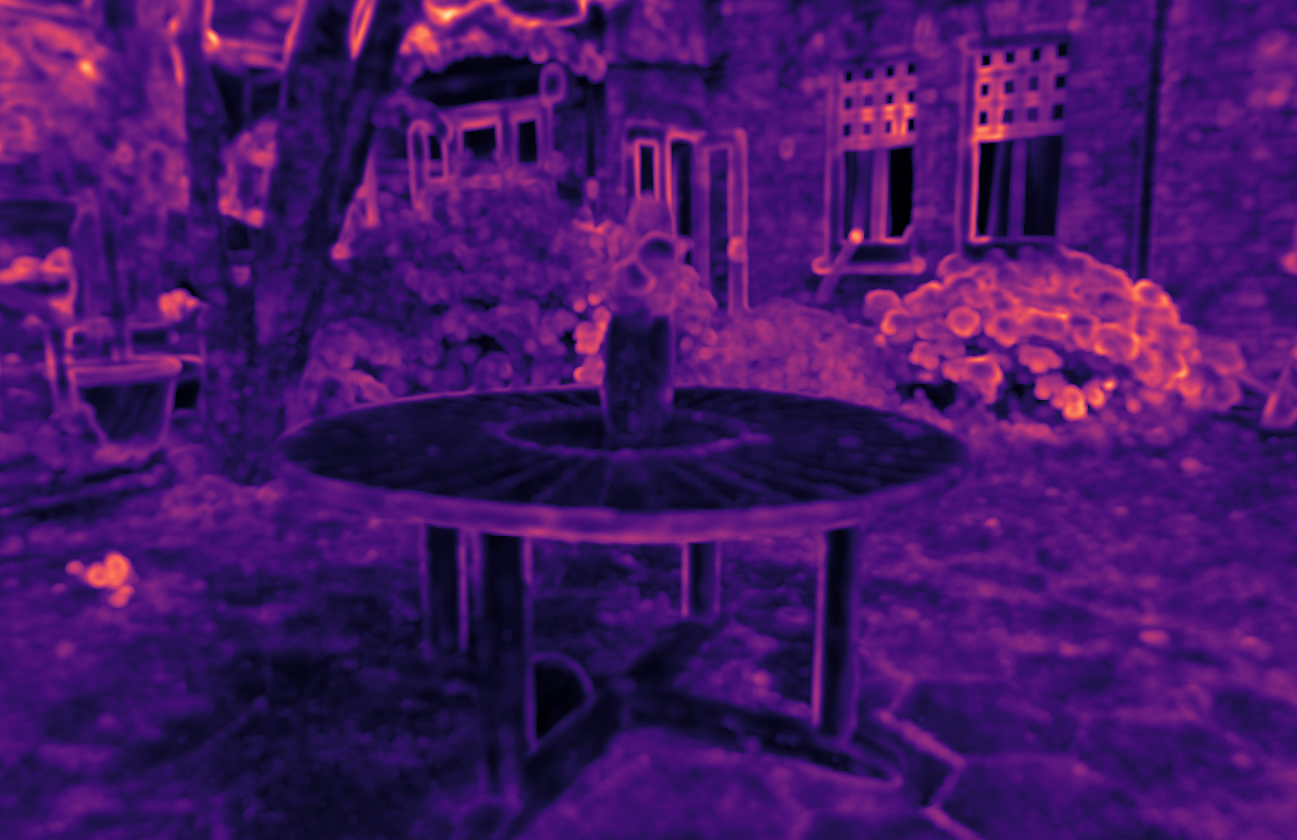} &
        \includegraphics[width=0.32\textwidth]{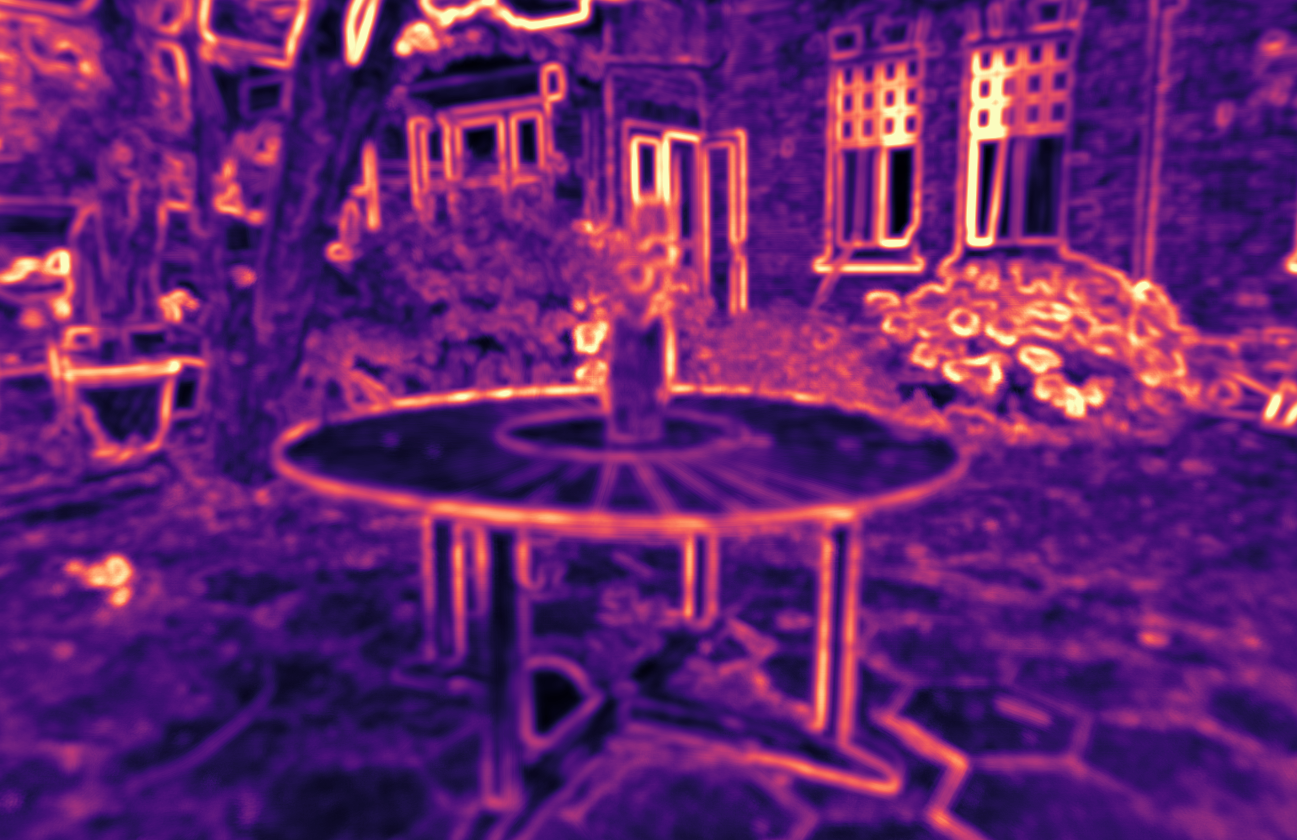}
    \end{tabular}
    \caption{\textbf{Rendered mean and variance under pose uncertainty.}
    The top row shows mean RGB images and the bottom row shows variance
    maps for the same \textit{garden} view at
    $\boldsymbol{\Sigma}_{\xi}=10^{-5}\mathbf I_6$.
    The Monte Carlo reference uses 2,048 pose samples.
    The two analytic formulations share the same mean but predict
    different variances.}
    \label{fig:mc_moments_visual}
\end{figure*}

We compare the Bernoulli and continuous-footprint formulations with
Monte Carlo rendering on the first 20 views of the Mip-NeRF~360
\textit{garden} scene. For each view, we use a diagonal pose covariance
$\boldsymbol{\Sigma}_{\xi}=\nu\mathbf I_6$, with the same variance
$\nu\in\{0,10^{-7},10^{-6},10^{-5}\}$ along all six translation and
rotation axes. At each variance level, we render 2,048 sampled camera
poses per view to estimate the reference mean and per-channel variance
images. Figure~\ref{fig:mc_moments} reports the RMSE of each analytic
estimate against its Monte Carlo reference.

Both formulations predict the same mean RGB image, which closely
matches the Monte Carlo mean at low pose uncertainty. The mean error
increases with pose variance. The continuous formulation also closely
matches the reference variance at low uncertainty. The Bernoulli
formulation exhibits a larger variance discrepancy even at a fixed
pose, because random coverage can change the rendered RGB value
whenever a primitive's color differs from the color composited behind
it. This discrepancy does not grow as pose variance increases over
the tested range.

Figure~\ref{fig:mc_moments_visual} shows one view of \textit{garden}
at a per-axis pose variance of $\nu=10^{-5}$, the largest value tested.
The Bernoulli and continuous-footprint formulations produce the same
mean RGB image, with blur similar to that of the Monte Carlo mean.
Both analytic variance maps capture spatial patterns visible in the
Monte Carlo reference. For example, all three maps show higher variance
along the tabletop rim and window frames than in the interior of the
tabletop.

%% file: probproj_references.bib
@article{kerbl2023gaussians,
  author  = {Kerbl, Bernhard and Kopanas, Georgios and Leimk{\"u}hler, Thomas and Drettakis, George},
  title   = {{3D} Gaussian Splatting for Real-Time Radiance Field Rendering},
  journal = {ACM Transactions on Graphics},
  volume  = {42},
  number  = {4},
  month   = jul,
  year    = {2023},
  url     = {https://repo-sam.inria.fr/fungraph/3d-gaussian-splatting/}
}

@article{huang2025threeRGS,
  author  = {Huang, Zhisheng and Wang, Peng and Zhang, Jingdong and Liu, Yuan and Li, Xin and Wang, Wenping},
  title   = {{3R-GS}: Best Practice in Optimizing Camera Poses Along with {3DGS}},
  journal = {arXiv preprint arXiv:2504.04294},
  year    = {2025},
  url     = {https://arxiv.org/abs/2504.04294}
}

@article{meuleman2025onthefly,
  author  = {Meuleman, Andreas and Shah, Ishaan and Lanvin, Alexandre and Kerbl, Bernhard and Drettakis, George},
  title   = {On-the-fly Reconstruction for Large-Scale Novel View Synthesis from Unposed Images},
  journal = {ACM Transactions on Graphics},
  volume  = {44},
  number  = {4},
  year    = {2025},
  url     = {https://repo-sam.inria.fr/nerphys/on-the-fly-nvs/}
}

@inproceedings{fu2024colmapfree,
  author    = {Fu, Yang and Liu, Sifei and Kulkarni, Amey and Kautz, Jan and Efros, Alexei A. and Wang, Xiaolong},
  title     = {{COLMAP}-Free {3D} Gaussian Splatting},
  booktitle = {Proceedings of the IEEE/CVF Conference on Computer Vision and Pattern Recognition (CVPR)},
  month     = jun,
  year      = {2024},
  pages     = {20796--20805},
  url       = {https://arxiv.org/abs/2312.07504}
}

@inproceedings{lin2021barf,
  author    = {Lin, Chen-Hsuan and Ma, Wei-Chiu and Torralba, Antonio and Lucey, Simon},
  title     = {{BARF}: Bundle-Adjusting Neural Radiance Fields},
  booktitle = {IEEE International Conference on Computer Vision (ICCV)},
  year      = {2021},
  url       = {https://arxiv.org/abs/2104.06405}
}

@inproceedings{wang2024dust3r,
  author    = {Wang, Shuzhe and Leroy, Vincent and Cabon, Yohann and Chidlovskii, Boris and Revaud, Jerome},
  title     = {{DUSt3R}: Geometric {3D} Vision Made Easy},
  booktitle = {Proceedings of the IEEE/CVF Conference on Computer Vision and Pattern Recognition (CVPR)},
  year      = {2024},
  url       = {https://arxiv.org/abs/2312.14132}
}

@inproceedings{wang2025vggt,
  author    = {Wang, Jianyuan and Chen, Minghao and Karaev, Nikita and Vedaldi, Andrea and Rupprecht, Christian and Novotny, David},
  title     = {{VGGT}: Visual Geometry Grounded Transformer},
  booktitle = {Proceedings of the IEEE/CVF Conference on Computer Vision and Pattern Recognition (CVPR)},
  year      = {2025},
  url       = {https://vgg-t.github.io/}
}

@article{liao2025litegs,
  author  = {Liao, Kaimin and Wang, Hua and Chen, Zhi and Wang, Luchao and Tang, Yaohua},
  title   = {{LiteGS}: A High-performance Framework to Train {3DGS} in Subminutes via System and Algorithm Codesign},
  journal = {arXiv preprint arXiv:2503.01199},
  year    = {2025},
  doi     = {10.48550/arXiv.2503.01199},
  url     = {https://arxiv.org/abs/2503.01199}
}

@inproceedings{zhao2024badgaussians,
  author    = {Zhao, Lingzhe and Wang, Peng and Liu, Peidong},
  title     = {{BAD-Gaussians}: Bundle Adjusted Deblur Gaussian Splatting},
  booktitle = {European Conference on Computer Vision (ECCV)},
  year      = {2024},
  url       = {https://arxiv.org/abs/2403.11831}
}

@inproceedings{sturm2012benchmark,
  author    = {Sturm, J. and Engelhard, N. and Endres, F. and Burgard, W. and Cremers, D.},
  title     = {A Benchmark for the Evaluation of {RGB-D SLAM} Systems},
  booktitle = {IEEE/RSJ International Conference on Intelligent Robots and Systems (IROS)},
  year      = {2012},
  pages     = {573--580},
  doi       = {10.1109/IROS.2012.6385773},
  url       = {https://cvg.cit.tum.de/members/cremers/publications?key=sturm12iros}
}

@inproceedings{barron2022mipnerf360,
  author    = {Barron, Jonathan T. and Mildenhall, Ben and Verbin, Dor and Srinivasan, Pratul P. and Hedman, Peter},
  title     = {{Mip-NeRF 360}: Unbounded Anti-Aliased Neural Radiance Fields},
  booktitle = {Proceedings of the IEEE/CVF Conference on Computer Vision and Pattern Recognition (CVPR)},
  year      = {2022},
  pages     = {5470--5479},
  url       = {https://openaccess.thecvf.com/content/CVPR2022/html/Barron_Mip-NeRF_360_Unbounded_Anti-Aliased_Neural_Radiance_Fields_CVPR_2022_paper.html}
}

@article{knapitsch2017tanks,
  author  = {Knapitsch, Arno and Park, Jaesik and Zhou, Qian-Yi and Koltun, Vladlen},
  title   = {Tanks and Temples: Benchmarking Large-Scale Scene Reconstruction},
  journal = {ACM Transactions on Graphics},
  volume  = {36},
  number  = {4},
  year    = {2017},
  url     = {https://www.tanksandtemples.org/index}
}

@article{wang2004ssim,
  author  = {Wang, Zhou and Bovik, Alan C. and Sheikh, Hamid R. and Simoncelli, Eero P.},
  title   = {Image Quality Assessment: From Error Visibility to Structural Similarity},
  journal = {IEEE Transactions on Image Processing},
  volume  = {13},
  number  = {4},
  pages   = {600--612},
  year    = {2004},
  doi     = {10.1109/TIP.2003.819861},
  url     = {https://ece.uwaterloo.ca/~z70wang/publications/ssim.html}
}

@inproceedings{zhang2018perceptual,
  author    = {Zhang, Richard and Isola, Phillip and Efros, Alexei A. and Shechtman, Eli and Wang, Oliver},
  title     = {The Unreasonable Effectiveness of Deep Features as a Perceptual Metric},
  booktitle = {Proceedings of the IEEE Conference on Computer Vision and Pattern Recognition (CVPR)},
  year      = {2018},
  pages     = {586--595},
  url       = {https://openaccess.thecvf.com/content_cvpr_2018/html/Zhang_The_Unreasonable_Effectiveness_CVPR_2018_paper.html}
}

@article{umeyama1991least,
  author  = {Umeyama, Shinji},
  title   = {Least-Squares Estimation of Transformation Parameters Between Two Point Patterns},
  journal = {IEEE Transactions on Pattern Analysis and Machine Intelligence},
  volume  = {13},
  number  = {4},
  pages   = {376--380},
  year    = {1991},
  url     = {https://ieeexplore.ieee.org/abstract/document/88573/}
}

@inproceedings{duisterhof2025mast3rsfm,
  author    = {Duisterhof, Bardienus Pieter and Zust, Lojze and Weinzaepfel, Philippe and Leroy, Vincent and Cabon, Yohann and Revaud, Jerome},
  title     = {{MASt3R-SfM}: A Fully-Integrated Solution for Unconstrained Structure-from-Motion},
  booktitle = {International Conference on 3D Vision (3DV)},
  year      = {2025},
  url       = {https://openreview.net/forum?id=5uw1GRBFoT}
}

@article{park2023camp,
  author  = {Park, Keunhong and Henzler, Philipp and Mildenhall, Ben and Barron, Jonathan T. and Martin-Brualla, Ricardo},
  title   = {{CamP}: Camera Preconditioning for Neural Radiance Fields},
  journal = {ACM Transactions on Graphics},
  year    = {2023},
  url     = {https://camp-nerf.github.io/}
}

@article{botashev2024gsloc,
  author  = {Botashev, Kazii and Pyatov, Vladislav and Ferrer, Gonzalo and Lefkimmiatis, Stamatios},
  title   = {{GSLoc}: Visual Localization with {3D} Gaussian Splatting},
  journal = {arXiv preprint arXiv:2410.06165},
  year    = {2024},
  url     = {https://arxiv.org/abs/2410.06165}
}

@article{savantaira2025uncertainty,
  author  = {Savant Aira, Luca and Valsesia, Diego and Magli, Enrico},
  title   = {Modeling Uncertainty for Gaussian Splatting},
  journal = {IEEE Transactions on Neural Networks and Learning Systems},
  year    = {2025},
  url     = {https://smartdata.polito.it/publications/modeling-uncertainty-for-gaussian-splatting/}
}

@inproceedings{kong2026ugsloc,
  author    = {Kong, Mangyu and Lee, Jaewon and Lee, Seongwon and Kim, Euntai},
  title     = {Rethinking Pose Refinement in {3D} Gaussian Splatting under Pose Prior and Geometric Uncertainty},
  booktitle = {Proceedings of the IEEE/CVF Conference on Computer Vision and Pattern Recognition (CVPR)},
  year      = {2026},
  url       = {https://arxiv.org/abs/2603.16538}
}

@article{kong2026moge,
       author = {{Kong}, Lingyu and {Li}, Ruicheng and {Wang}, Ruicheng and {Xu}, Sicheng and {Yao}, Chengtang and {Xiang}, Jianfeng and {Yang}, Jiaolong},
        title = "{MoGe-3: Fine-Detail Monocular Geometry Estimation with Self-Guided Sparse Volumetric Refinement}",
      journal = {arXiv e-prints},
         year = 2026,
        month = jul,
          eid = {arXiv:2607.17967},
        pages = {arXiv:2607.17967},
          doi = {10.48550/arXiv.2607.17967},
archivePrefix = {arXiv},
       eprint = {2607.17967},
 primaryClass = {cs.CV},
       adsurl = {https://ui.adsabs.harvard.edu/abs/2026arXiv260717967K}
}

@article{wang2021nerfmm,
  author  = {Wang, Zirui and Wu, Shangzhe and Xie, Weidi and Chen, Min and Prisacariu, Victor Adrian},
  title   = {{NeRF--}: Neural Radiance Fields Without Known Camera Parameters},
  journal = {arXiv preprint arXiv:2102.07064},
  year    = {2021},
  url     = {https://arxiv.org/abs/2102.07064}
}

@inproceedings{bian2023nopenerf,
  author    = {Bian, Wenjing and Wang, Zirui and Li, Kejie and Bian, Jia-Wang and Prisacariu, Victor Adrian},
  title     = {{NoPe-NeRF}: Optimising Neural Radiance Field With No Pose Prior},
  booktitle = {Proceedings of the IEEE/CVF Conference on Computer Vision and Pattern Recognition (CVPR)},
  year      = {2023},
  pages     = {4160--4169},
  url       = {https://openaccess.thecvf.com/content/CVPR2023/html/Bian_NoPe-NeRF_Optimising_Neural_Radiance_Field_With_No_Pose_Prior_CVPR_2023_paper.html}
}

@inproceedings{truong2023sparf,
  author    = {Truong, Prune and Rakotosaona, Marie-Julie and Manhardt, Fabian and Tombari, Federico},
  title     = {{SPARF}: Neural Radiance Fields From Sparse and Noisy Poses},
  booktitle = {Proceedings of the IEEE/CVF Conference on Computer Vision and Pattern Recognition (CVPR)},
  year      = {2023},
  pages     = {4190--4200},
  url       = {https://openaccess.thecvf.com/content/CVPR2023/html/Truong_SPARF_Neural_Radiance_Fields_From_Sparse_and_Noisy_Poses_CVPR_2023_paper.html}
}

@inproceedings{matsuki2024gaussianslam,
  author    = {Matsuki, Hidenobu and Murai, Riku and Kelly, Paul H. J. and Davison, Andrew J.},
  title     = {Gaussian Splatting {SLAM}},
  booktitle = {Proceedings of the IEEE/CVF Conference on Computer Vision and Pattern Recognition (CVPR)},
  year      = {2024},
  pages     = {18039--18048},
  url       = {https://rmurai.co.uk/projects/GaussianSplattingSLAM/}
}

@inproceedings{keetha2024splatam,
  author    = {Keetha, Nikhil and Karhade, Jay and Jatavallabhula, Krishna Murthy and Yang, Gengshan and Scherer, Sebastian and Ramanan, Deva and Luiten, Jonathon},
  title     = {{SplaTAM}: Splat, Track \& Map {3D} Gaussians for Dense {RGB-D SLAM}},
  booktitle = {Proceedings of the IEEE/CVF Conference on Computer Vision and Pattern Recognition (CVPR)},
  year      = {2024},
  pages     = {21357--21366},
  url       = {https://spla-tam.github.io/}
}

@inproceedings{wei2025pcrgs,
  author    = {Wei, Yu and Zhang, Jiahui and Zhang, Xiaoqin and Shao, Ling and Lu, Shijian},
  title     = {{PCR-GS}: {COLMAP}-Free {3D} Gaussian Splatting via Pose Co-Regularizations},
  booktitle = {Proceedings of the IEEE/CVF International Conference on Computer Vision (ICCV)},
  year      = {2025},
  pages     = {26499--26508},
  url       = {https://openaccess.thecvf.com/content/ICCV2025/html/Wei_PCR-GS_COLMAP-Free_3D_Gaussian_Splatting_via_Pose_Co-Regularizations_ICCV_2025_paper.html}
}

@inproceedings{leroy2024mast3r,
  author    = {Leroy, Vincent and Cabon, Yohann and Revaud, J{\'e}r{\^o}me},
  title     = {Grounding Image Matching in {3D} with {MASt3R}},
  booktitle = {European Conference on Computer Vision (ECCV)},
  year      = {2024},
  url       = {https://www.ecva.net/papers/eccv_2024/papers_ECCV/html/9080_ECCV_2024_paper.php}
}

@inproceedings{kheradmand2024mcmc,
  author    = {Kheradmand, Shakiba and Rebain, Daniel and Sharma, Gopal and Sun, Weiwei and Tseng, Yang-Che and Isack, Hossam and Kar, Abhishek and Tagliasacchi, Andrea and Yi, Kwang Moo},
  title     = {{3D} Gaussian Splatting as Markov Chain Monte Carlo},
  booktitle = {Advances in Neural Information Processing Systems},
  volume    = {37},
  year      = {2024},
  url       = {https://proceedings.neurips.cc/paper_files/paper/2024/hash/93be245fce00a9bb2333c17ceae4b732-Abstract-Conference.html}
}

@inproceedings{mallick2024taming,
author = {Mallick, Saswat Subhajyoti and Goel, Rahul and Kerbl, Bernhard and Steinberger, Markus and Carrasco, Francisco Vicente and De La Torre, Fernando},
title = {Taming 3DGS: High-Quality Radiance Fields with Limited Resources},
year = {2024},
isbn = {9798400711312},
publisher = {Association for Computing Machinery},
address = {New York, NY, USA},
url = {https://doi.org/10.1145/3680528.3687694},
doi = {10.1145/3680528.3687694},
booktitle = {SIGGRAPH Asia 2024 Conference Papers},
articleno = {2},
numpages = {11},
location = {Tokyo, Japan},
series = {SA '24}
}

@inproceedings{ren2026fastgs,
  author    = {Ren, Shiwei and Wen, Tianci and Fang, Yongchun and Lu, Biao},
  title     = {{FastGS}: Training {3D} Gaussian Splatting in 100 Seconds},
  booktitle = {Proceedings of the IEEE/CVF Conference on Computer Vision and Pattern Recognition (CVPR)},
  year      = {2026},
  pages     = {26094--26103},
  url       = {https://openaccess.thecvf.com/content/CVPR2026/html/Ren_FastGS_Training_3D_Gaussian_Splatting_in_100_Seconds_CVPR_2026_paper.html}
}

@inproceedings{chng2022garf,
  author    = {Chng, Shin-Fang and Ramasinghe, Sameera and Sherrah, Jamie and Lucey, Simon},
  title     = {Gaussian Activated Neural Radiance Fields for High Fidelity Reconstruction and Pose Estimation},
  booktitle = {European Conference on Computer Vision (ECCV)},
  year      = {2022},
  url       = {https://github.com/sfchng/Gaussian-Activated-Radiance-Fields}
}

@inproceedings{barron2021mipnerf,
  author    = {Barron, Jonathan T. and Mildenhall, Ben and Tancik, Matthew and Hedman, Peter and Martin-Brualla, Ricardo and Srinivasan, Pratul P.},
  title     = {{Mip-NeRF}: A Multiscale Representation for Anti-Aliasing Neural Radiance Fields},
  booktitle = {Proceedings of the IEEE/CVF International Conference on Computer Vision (ICCV)},
  year      = {2021},
  pages     = {5855--5864},
  url       = {https://openaccess.thecvf.com/content/ICCV2021/html/Barron_Mip-NeRF_A_Multiscale_Representation_for_Anti-Aliasing_Neural_Radiance_Fields_ICCV_2021_paper.html}
}

@inproceedings{yu2024mipsplatting,
  author    = {Yu, Zehao and Chen, Anpei and Huang, Binbin and Sattler, Torsten and Geiger, Andreas},
  title     = {{Mip-Splatting}: Alias-free {3D} Gaussian Splatting},
  booktitle = {Proceedings of the IEEE/CVF Conference on Computer Vision and Pattern Recognition (CVPR)},
  year      = {2024},
  pages     = {19447--19456},
  url       = {https://openaccess.thecvf.com/content/CVPR2024/html/Yu_Mip-Splatting_Alias-free_3D_Gaussian_Splatting_CVPR_2024_paper.html}
}

@inproceedings{pan2022activenerf,
  author    = {Pan, Xuran and Lai, Zihang and Song, Shiji and Huang, Gao},
  title     = {{ActiveNeRF}: Learning Where to See with Uncertainty Estimation},
  booktitle = {European Conference on Computer Vision (ECCV)},
  year      = {2022},
  url       = {https://www.ecva.net/papers/eccv_2022/papers_ECCV/html/7175_ECCV_2022_paper.php}
}

@inproceedings{goli2024bayesrays,
  author    = {Goli, Lily and Reading, Cody and Sell{\'a}n, Silvia and Jacobson, Alec and Tagliasacchi, Andrea},
  title     = {Bayes' Rays: Uncertainty Quantification for Neural Radiance Fields},
  booktitle = {Proceedings of the IEEE/CVF Conference on Computer Vision and Pattern Recognition (CVPR)},
  year      = {2024},
  pages     = {20061--20070},
  url       = {https://openaccess.thecvf.com/content/CVPR2024/html/Goli_Bayes_Rays_Uncertainty_Quantification_for_Neural_Radiance_Fields_CVPR_2024_paper.html}
}

@inproceedings{lee2024deblurring,
  author    = {Lee, Byeonghyeon and Lee, Howoong and Sun, Xiangyu and Ali, Usman and Park, Eunbyung},
  title     = {Deblurring {3D} Gaussian Splatting},
  booktitle = {European Conference on Computer Vision (ECCV)},
  year      = {2024},
  url       = {https://www.ecva.net/papers/eccv_2024/papers_ECCV/html/7539_ECCV_2024_paper.php}
}
